\documentclass{article}

\ifdefined\XeTeXversion
  \usepackage[OT1]{fontenc}
\fi

\usepackage{microtype}
\usepackage{graphicx}
\usepackage{subcaption}
\usepackage{booktabs}
\usepackage{multirow}
\usepackage{array}
\usepackage[hyperfootnotes=false]{hyperref}
\usepackage[numbered]{bookmark}

\let\preprintcontentsline\addcontentsline
\usepackage[preprint]{icml2027}
\let\addcontentsline\preprintcontentsline
\hypersetup{pdfsubject={Preprint},bookmarksdepth=2}

\usepackage{amsmath}
\usepackage{amssymb}
\usepackage{mathtools}
\usepackage{amsthm}
\usepackage[capitalize,noabbrev]{cleveref}

\theoremstyle{plain}
\newtheorem{theorem}{Theorem}[section]
\newtheorem{proposition}[theorem]{Proposition}

\theoremstyle{definition}

\theoremstyle{remark}

\newcommand{\R}{\mathbb{R}}
\newcommand{\E}{\mathbb{E}}

\newcommand{\KL}{D_{\mathrm{KL}}}
\newcommand{\bb}{\mathbf{b}}
\newcommand{\bh}{\mathbf{h}}
\newcommand{\bv}{\mathbf{v}}

\newcommand{\bu}{\mathbf{u}}
\newcommand{\by}{\mathbf{y}}
\newcommand{\bs}{\mathbf{s}}
\newcommand{\OM}{\mathrm{O}(M)}

\icmltitlerunning{Inside a Visual Token}

\begin{document}

\twocolumn[
  \icmltitle{Inside a Visual Token: Modeling Bit Dependencies with Walsh Amplitudes}

  \icmlsetsymbol{equal}{*}

  \begin{icmlauthorlist}
    \icmlauthor{Zehao Chen}{hit}
    \icmlauthor{Guojun Liu}{hit}
  \end{icmlauthorlist}

  \icmlaffiliation{hit}{Harbin Institute of Technology}

  \icmlcorrespondingauthor{Zehao Chen}{darx1024@gmail.com}

  \icmlkeywords{Binary Visual Tokens, Walsh-Fourier Analysis, Squared Amplitude Models, Exact Likelihood, Classifier-Free Guidance, Autoregressive Image Generation}

  \vskip 0.3in
]

\printAffiliationsAndNotice{}

\begin{abstract}
Multiplying exact bit marginals can still underestimate the probability of common visual tokens. WalshDeg2 models the bits jointly by reweighting a learned product distribution with squared degree-two Walsh amplitudes and a positive tail. One network pass per context branch supports exact likelihoods and $O(Mk^2)$ sampling for $M$ channels and $k$ bits. On two frozen Imagenette contexts, four channels recover about $74\%$ of the validation NLL gain from independent bits to bit autoregression, versus $28\%$ for a parameter-matched Bernoulli mixture. On frozen BitDance-B and H, the gated eight-channel head generates single images about four times as fast as official 20-step diffusion on an RTX~4090 at a cost of about one ImageNet-1k FID point.
\end{abstract}

% ============================================================================
\section{Introduction}
\label{sec:intro}

With a lookup-free binary tokenizer~\citep{yu2024magvit2,zhao2025bsq,han2025infinity,zhao2025qlip,bitdance2026}, each visual token is a vector $\bb\in\{0,1\}^k$. Given the backbone's spatial and semantic context $\bh$, the output head must decide which combinations of bits are plausible together.

\begin{figure*}[t]
\centering
\includegraphics[width=\textwidth]{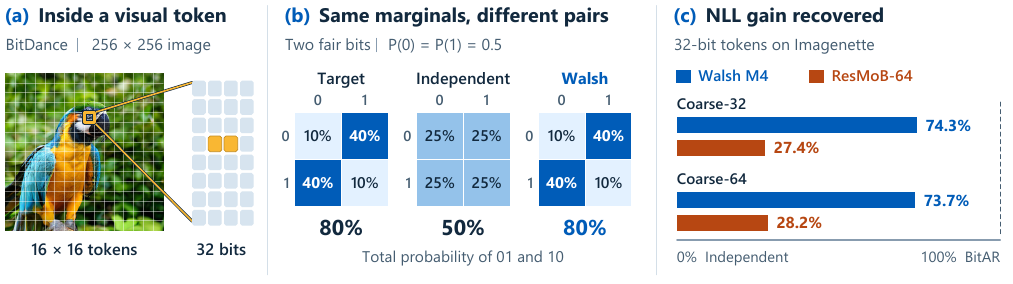}
\caption{\textbf{Inside a visual token.} (a) A BitDance-B sample illustrates the $16\times16$ grid of 32-bit tokens. The highlighted bits are schematic. (b) A squared Walsh amplitude with a product tail recovers the two-bit law in the text. (c) Validation NLL reduction on two frozen Imagenette contexts, relative to independent prediction ($0\%$) and 32-step bit autoregression ($100\%$).}
\label{fig:motivation_nll}
\end{figure*}

Consider two fair bits (Figure~\ref{fig:motivation_nll}). Suppose $01$ and $10$ each occur with probability $0.4$, and $00$ and $11$ with $0.1$ each. Multiplying the exact marginals assigns every outcome probability $0.25$. The two common patterns receive only $50\%$ of the mass despite occurring $80\%$ of the time. This costs $0.278$ bits per token in excess negative log-likelihood (NLL). A 32-bit token poses the same problem over four billion patterns.
\begin{quote}\vspace{-3pt}
\emph{How much dependence inside a token can one network pass per context branch capture while keeping likelihoods exact and sampling tractable?}
\vspace{-3pt}\end{quote}

We give each head the same coarse view of an Imagenette image. We measure the NLL gain of a 32-step bit-autoregressive predictor (BitAR) over independent bits. In one pass, four-channel WalshDeg2 recovers more than twice as much of this gain as a similarly sized Bernoulli mixture (Section~\ref{sec:motivation}).

Existing heads make different compromises (Table~\ref{tab:taxonomy}). A flat softmax needs $2^k$ logits. Independent bit prediction~\citep{zhao2025bsq,han2025infinity} uses only $k$, and grouping bits trades larger outputs for within-group dependence~\citep{luo2024openmagvit2,weber2024maskbit}. Masked bit modeling (BAR, \citealt{bar2026}) and continuous binary diffusion (BitDance, \citealt{bitdance2026}, following \citealt{li2024mar}) use repeated neural evaluations to couple the bits. Bernoulli mixtures offer exact likelihoods in a single pass. Their nonnegative components can, however, require high rank even for a collection of pairwise couplings (Theorem~\ref{thm:separation}).

\begin{table*}[tb]
\centering
\caption{\textbf{Output heads for a $k$-bit token.} Extra NFE counts neural predictions after the first per context branch. We exclude one-time context projections and list sampling updates separately.}
\label{tab:taxonomy}
\vskip 0.08in
\footnotesize
\setlength{\tabcolsep}{2.5pt}
\begin{tabular*}{\textwidth}{@{\extracolsep{\fill}}lcccccc@{}}
\toprule
Head family & \shortstack{Exact\\NLL} & \shortstack{Bit\\dependence} & \shortstack{Extra\\NFE} & \shortstack{Sampling\\updates} & \shortstack{Sampling\\arithmetic} & \shortstack{Output\\dimension} \\
\midrule
Flat softmax & Yes & Arbitrary & $0$ & $1$ cat. & $O(2^k)$ & $2^k$ \\
Independent bits & Yes & None & $0$ & $k$ par. & $O(k)$ & $k$ \\
Independent groups & Yes & Within group & $0$ & $G$ par. & $O(G 2^{k/G})$ & $G 2^{k/G}$ \\
AR groups\textsuperscript{a} & Yes & Across groups & $G{-}1$ & $G$ seq. & $O(G(d_h^2{+}2^{k/G}))$ & $2^{k/G}$/step \\
Masked groups\textsuperscript{a} & Approx. & Across groups & $T_{\mathrm{in}}{-}1$ & $T_{\mathrm{in}}$ & $O(T_{\mathrm{in}}G(d_h^2{+}2^{k/G}))$ & $G2^{k/G}$/step \\
Masked bits (BAR) & Order-specific & Full & $T_{\mathrm{in}}{-}1$ & $T_{\mathrm{in}}$ & $O(T_{\mathrm{in}} k d_h^2)$ & $k$/step \\
Bit diffusion & No & Full & $T_{\mathrm{in}}$ & $T_{\mathrm{in}}{+}1$ & $O(T_{\mathrm{in}} d_h^2)$ & $k$/step \\
ResidualMoB & Yes & Mixture & $0$ & $1$ or $k$ & $O(Rk)$ & $(R{+}1)k{+}R{+}1$ \\
\midrule
\textbf{WalshDeg2} & \textbf{Yes} & \textbf{Signed pairs} & \textbf{$0$} & \textbf{$k$ seq.} & \textbf{$O(Mk^2)$} & \textbf{$MD{+}k{+}1$} \\
\bottomrule
\end{tabular*}
\vskip 0.04in
\begin{minipage}{\textwidth}
\scriptsize $G$ counts groups, $R$ mixture components and $M$ amplitude channels. $D=1+k+\binom{k}{2}$ and $d_h$ is head width. BAR makes $T_{\mathrm{in}}$ masked predictions after initialization. Diffusion makes $T_{\mathrm{in}}$ solver predictions plus a terminal prediction. Mixtures use $k$ updates with posterior CFG. \textsuperscript{a}We count one group per autoregressive step~\citep{luo2024openmagvit2} and all groups per masked iteration~\citep{weber2024maskbit}.
\end{minipage}
\end{table*}

WalshDeg2 starts with a context-dependent product reference $\mu_{\bh}$. Within each channel, signed terms amplify some patterns and cancel on others. Squaring their sum keeps the probabilities nonnegative. The reference controls how concentrated the distribution can be. A uniform reference imposes a likelihood ceiling regardless of channel count (Proposition~\ref{prop:uniform_ceiling}). A learned reference can exceed that ceiling and supplies a positive tail wherever amplitudes cancel.

Building on squared densities and non-monotone circuits~\citep{tsuchida2023snefy,loconte2024subtractive,tsuchida2025squared}, we use a Walsh basis orthonormal under $\mu_{\bh}$. Parseval's identity gives both the normalizer and a recursion for sampling successive bits. Classifier-free guidance (CFG, \citealt{ho2022cfg,sanchez2023cfg}) poses a further problem. Two sets of amplitudes can represent the same distribution yet produce different guided samples under direct extrapolation. Dual-Parseval guidance instead combines next-bit probabilities and is invariant to independent channel rotations.

We make three contributions.
\begin{enumerate}
\item \textbf{A joint head for binary tokens.} We combine a learned product reference with signed pairwise amplitudes and a positive tail. We characterize the resulting family through a finite-dimensional separation from low-rank mixtures and a bound on its unfolding rank.
\item \textbf{Exact inference and invariant guidance.} Partial Parseval updates sample $k$ bits in $O(Mk^2)$ arithmetic with no further neural calls. We bound the spherical score at fixed reference and tail weight, and fuse guided sampling into one Triton kernel.
\item \textbf{From likelihood to generation.} On BitDance-32, a four-channel head improves likelihood over a parameter-matched mixture in both joint training and frozen-backbone distillation. We measure how these gains translate into image quality and end-to-end latency on pretrained BitDance-B and H.
\end{enumerate}

% ============================================================================
\section{Conditional Bit Dependence in Binary Visual Tokens}
\label{sec:motivation}

Lookup-free binary tokenizers encourage high marginal bit entropy~\citep{yu2024magvit2,zhao2025bsq}. On Imagenette validation images ($3{,}925$ images, $1{,}004{,}800$ tokens), the mean marginal entropy of the 32 bits from BitDance \texttt{ae\_d16c32} is $0.9925$ bits. These marginals leave open how much dependence remains once the head observes spatial context $\bh$.

To probe conditional dependence we fit independent and 32-step bit-autoregressive heads under five conditioning regimes on Imagenette (up to $80{,}000$ validation tokens). Their NLL difference $\Delta_{\mathrm{corr}}$ combines conditional total correlation with estimation error. We average the autoregressive losses over two bit orders.
The largest gaps occur when the context is a downsampled view of the target image (Coarse-32 and Coarse-64). These contexts also yield the strongest pairwise correlations between standardized bit residuals. In both cases, just $10\%$ of the pairs account for more than half of the positive squared-correlation mass (Table~\ref{tab:context_probe}). This concentration motivates a pairwise correction to a product model.

\begin{table}[tb]
\centering
\caption{\textbf{Likelihood recovery on Imagenette.} Each frozen context uses $100{,}000$ validation tokens from $2{,}048$ images. We report best-epoch NLL (bits/token, lower is better) and the fraction $\eta$ of the BitAR gain recovered.}
\label{tab:recovery}
\vskip 0.06in
\footnotesize
\setlength{\tabcolsep}{2.2pt}
\begin{tabular*}{\columnwidth}{@{\extracolsep{\fill}}lrrrrr@{}}
\toprule
Head & Params & \multicolumn{2}{c}{Coarse-32} & \multicolumn{2}{c}{Coarse-64} \\
\cmidrule(lr){3-4} \cmidrule(lr){5-6}
& & NLL & $\eta$ & NLL & $\eta$ \\
\midrule
IndBCE & 8.2K & 26.2400 & 0.0\% & 22.7465 & 0.0\% \\
GroupSM ($4{\times}8$) & 329K & 26.3311 & $-10.3\%$ & 22.7618 & $-1.6\%$ \\
ResMoB-32 & 412K & 26.0165 & 25.3\% & 22.4614 & 29.0\% \\
ResMoB-64 & 684K & 25.9978 & 27.4\% & 22.4689 & 28.2\% \\
\textbf{Walsh $M=4$} & 685K & \textbf{25.5835} & \textbf{74.3\%} & \textbf{22.0209} & \textbf{73.7\%} \\
\textbf{Walsh $M=8$} & 1.23M & \textbf{25.5832} & \textbf{74.3\%} & 22.0244 & 73.4\% \\
\midrule
BitAR (32-st) & 513K & 25.3560 & 100.0\% & 21.7624 & 100.0\% \\
\bottomrule
\end{tabular*}
\end{table}

For the recovery experiment we use a single bit order for BitAR and a separate subsample from the same validation pool as the probe. With $L$ denoting validation NLL, the fraction of the BitAR gain recovered is $\eta=(L_{\mathrm{BCE}}-L_{\mathrm{head}})/(L_{\mathrm{BCE}}-L_{\mathrm{BitAR}})$. At nearly equal parameter counts, four-channel WalshDeg2 recovers more of this gain than ResidualMoB-64 (ResMoB-64) in both contexts (Table~\ref{tab:recovery}). Grouping bits into blocks of eight gives slightly higher NLL than independent prediction.

% ============================================================================
\section{Method and Theoretical Analysis}
\label{sec:method}

\subsection{A Joint Distribution from Signed Bit Interactions}
\label{sec:head_def}

For the two fair bits in Figure~\ref{fig:motivation_nll}b, write $x_i=2b_i-1$. The product $x_1x_2$ tells us whether the bits agree. A single amplitude $\psi=1-\tfrac12 x_1x_2$ is larger when they disagree. Squaring and normalizing it under the uniform reference, then mixing in a quarter of that reference, gives probability $0.4$ to each unequal pair and $0.1$ to each equal pair. A two-component product mixture also fits this example. The distinction emerges when we model many such pairs at once (Theorem~\ref{thm:separation}).

\begin{figure*}[tb]
\centering
\includegraphics[width=\textwidth]{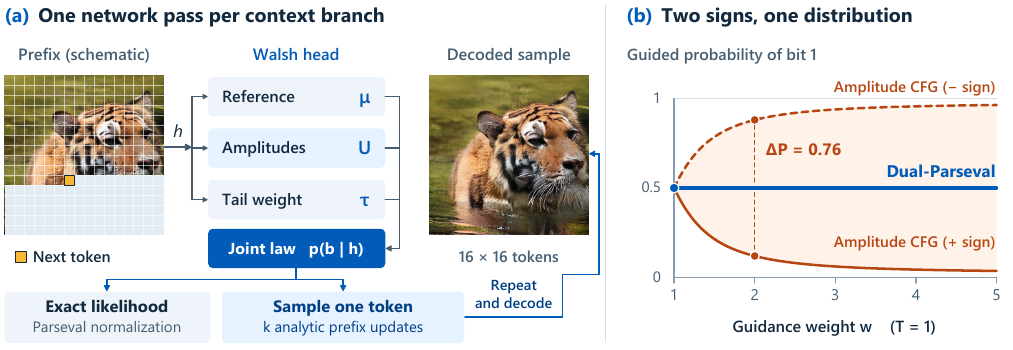}
\caption{\textbf{One prediction per context branch.} (a) The prefix is schematic, drawn on a completed BitDance-H sample. The head predicts $\mu_{\bh}$, $U$ and $\tau$ together. Sampling one token takes $k$ analytic updates. (b) A sign flip preserves the conditional law but changes the probability under amplitude extrapolation by $0.76$ at $w=2$ and $\tau=0.05$. Dual-Parseval gives $0.5$ for either sign.}
\label{fig:method}
\end{figure*}

For a token of $k$ bits, WalshDeg2 predicts a product reference, the coefficients of $M$ amplitudes and a tail weight from the same context $\bh\in\R^d$ in one pass (Figure~\ref{fig:method}a). Two parallel MLPs predict the reference and coefficients. A separate linear layer controls the tail.

\paragraph{A reference for each context.}
The first branch predicts logits $\ell_i$ and reference probabilities $p_i=\sigma(\ell_i)$, with a soft clamp on the logits to keep both outcomes possible. Let $\mu_{\bh}$ be the corresponding product of Bernoulli laws. We center and scale each bit under this reference,
\begin{equation}
\label{eq:basis}
z_i(b_i)=\frac{b_i-p_i}{\sqrt{p_i(1-p_i)}}, \qquad z_S(\bb)=\prod_{i\in S}z_i(b_i).
\end{equation}
Here $z_\emptyset=1$ and we suppress $\bh$ in the basis functions. Each $z_i$ has zero mean and unit variance. Independence under $\mu_{\bh}$ makes the $z_S$ an orthonormal Walsh basis~\citep{odonnell2014analysis}. The reference probabilities describe the bits before the joint correction. The final marginals can differ.

\paragraph{Signed amplitudes and a positive tail.}
Collect the constant, single-bit and pairwise terms in $\bv=(z_S)_{|S|\le 2}$, of dimension $D=1+k+\binom{k}{2}$. For $32$ bits this gives $529$ coefficients per channel. The second branch predicts $U\in\R^{M\times D}$ with rows $\bu_m=(u_{m,\emptyset},(u_{m,i})_i,(u_{m,ij})_{i<j})$. Within each channel of $\psi_\theta(\bb\mid\bh)=U\bv(\bb)$, signed terms can reinforce or cancel one another. Squaring before summing across channels gives a nonnegative weight. A gate predicts $\tau\in(\alpha_{\min},1)$ with $\alpha_{\min}=10^{-3}$. For $Z=\|U\|_F^2>0$, our conditional law is
\begin{equation}
\label{eq:density}
p_\theta(\bb\mid\bh)=\mu_{\bh}(\bb)\!\left[(1-\tau)\frac{\|U\bv(\bb)\|_2^2}{Z}+\tau\right].
\end{equation}
By Parseval's identity, $Z$ normalizes the squared amplitudes without summing over $2^k$ tokens. The tail preserves at least $\tau\mu_{\bh}(\bb)$ even at exact cancellation. When only constant terms are active, the model recovers independent prediction (Appendix~\ref{app:score}). Squaring pairwise terms can introduce interactions of up to four bits in the density ratio $p_\theta/\mu_{\bh}$ (Appendix~\ref{app:ceiling}).

\paragraph{Why learn the reference?}
Under a uniform reference every token has the same feature norm. This limits how much mass any one token can receive, even as we add channels.
\begin{proposition}[Uniform-reference concentration ceiling]
\label{prop:uniform_ceiling}
Fix $\mu_0(\bb)=2^{-k}$, $M\ge1$, $U\in\R^{M\times D}\setminus\{0\}$ and $\tau\in[0,1]$. For every $\bb$, the law in~\eqref{eq:density} satisfies
\begin{equation}
p_\theta(\bb \mid \bh) \le \frac{D}{2^k}, \qquad -\log_2 p_\theta(\bb \mid \bh) \ge k - \log_2 D.
\end{equation}
\end{proposition}

For $32$ bits, the floor is $22.953$ bits per token. On BitDance-32 Coarse-64, changing the reference from uniform to learned takes the four-channel head below this floor with the tail weight held fixed (Table~\ref{tab:app_struct}). Appendix~\ref{app:ceiling} gives the proof and parameterization.

\paragraph{Training.}
We minimize the exact negative log-likelihood in nats plus a penalty on the amplitude coefficients,
\begin{align}
\mathcal{L}(\theta) &= -\ln p_\theta(\bb \mid \bh) + \mathcal{R}(U), \nonumber \\
\mathcal{R}(U) &= \frac{\lambda_1 e_1 + \lambda_2 e_2}{Z} + \lambda_{\mathrm{L1}}\frac{\|U_2\|_1}{\sqrt{Z}}, \label{eq:reg}
\end{align}
where $e_1=\sum_{m,i}u_{m,i}^2$, $e_2=\sum_{m,i<j}u_{m,ij}^2$ and $U_2$ collects the pairwise coefficients. We report NLL in bits per token. The gated variant also learns which pairs to retain. Each sigmoid gate $g_{ij}$ scales the corresponding column of $U_2$ across all channels before computing the likelihood and penalty. We add $\lambda_{\mathrm{L1}}\,\mathrm{mean}(\mathbf g)$ to the loss. The elementwise $L_1$ term depends on channel orientation during training. The resulting distribution is invariant to channel rotations.

\subsection{Exact Sampling by Partial Parseval Updates}
\label{sec:parseval}

Fixing one bit turns its linear term into a constant and its interactions with other bits into linear terms. The other pairs stay intact. We need only update a constant $c_m$ and linear coefficients $a_{m,j}$ in each channel. Orthonormality turns the average over all suffixes into a sum of squared coefficients.

\begin{theorem}[Exact prefix recursion]
\label{thm:parseval}
Fix $\bh$, $k,M\in\mathbb N_+$, $p_i\in(0,1)$, $Z>0$ and $\tau\in[\alpha_{\min},1)$. Initialize $c_m^{(0)}=u_{m,\emptyset}$ and $a_{m,j}^{(0)}=u_{m,j}$. Precompute the suffix energies $R_{m,t}=\sum_{t<i<j\le k}u_{m,ij}^2$. Given the sampled prefix $\bb_{<t}$, evaluate both candidates $b\in\{0,1\}$ at position $t$ by
\begin{align}
c_m^{(t)}(b) &= c_m^{(t-1)} + a_{m,t}^{(t-1)} z_t(b), \nonumber \\
a_{m,j}^{(t)}(b) &= a_{m,j}^{(t-1)} + u_{m,tj} z_t(b) \quad (j > t), \label{eq:recurrence} \\
S_t(b) &= \sum_{m=1}^M \!\left[(c_m^{(t)}(b))^2 + \sum_{j=t+1}^k (a_{m,j}^{(t)}(b))^2 + R_{m,t}\right]\!. \nonumber
\end{align}
Here $S_t(b)$ is the resulting energy summed over channels. Under the reference, bit $t$ has masses $\mu_t(1)=p_t$ and $\mu_t(0)=1-p_t$. The exact next-bit probabilities are
\begin{align}
p_\theta(b_t = b \mid \bb_{<t}, \bh) &= \frac{W_t(b)}{W_t(1) + W_t(0)}, \label{eq:exact_cond} \\
W_t(b) &= \mu_t(b)\big[(1-\tau)S_t(b)+\tau Z\big]. \nonumber
\end{align}
Keeping the state $(c^{(t)},a^{(t)})$ for the sampled bit and repeating for $t=1,\ldots,k$ draws from~\eqref{eq:density} in $O(Mk^2)$ arithmetic with no further network calls.
\end{theorem}

\paragraph{Why the tail matters during sampling.}

A prefix with low amplitude energy gives the product tail more weight. If $S_{t-1}$ is the mean squared amplitude over completions under the reference,~\eqref{eq:exact_cond} automatically uses the posterior weight $\tau Z/[(1-\tau)S_{t-1}+\tau Z]$.

For a concrete example, take a uniform reference on two bits with $\tau=1/2$. Let $\psi(00,01,10,11)=(2,2,0,1)$. Observing $b_1=1$ rules out both high-amplitude patterns. The tail then carries most of the posterior mass and $P(b_2=1\mid b_1=1)=13/22$. Reusing the initial mixing weight gives $3/4$. Appendix~\ref{app:prefix} derives the posterior and the recursion.

\subsection{A Rank Separation for Paired Bits}
\label{sec:separation}

Squaring a weighted sum over $P$ disjoint pairs produces all $\binom{P}{2}$ products of two pairs. To compare this representation with mixtures, let $k=2P$, $s_i=2b_i-1$ and $x_r=s_{2r-1}s_{2r}$. Consider the target
\begin{equation}
\label{eq:target_pstar}
p^\star(\bs)=2^{-2P}\prod_{r=1}^{P}(1-\rho x_r).
\end{equation}
Unfold $q$ into a matrix $M_q$ with odd bits indexing rows and even bits indexing columns. Each product law then has rank one. Define $\mathcal E(q)=2^{2P}\|M_{p^\star}-M_q\|_F^2$.

\begin{theorem}[Finite-dimensional separation and rank limit]
\label{thm:separation}
Let $P\ge 2$, $0<\rho<1$, $a=P\rho^2<1-2\alpha_{\min}$ and $D_{\mathrm{pair}}=1+P+\binom{P}{2}$. A uniform-reference head $p_W$ with one channel, $\psi=1-\rho\sum_r x_r$ and $\tau=(1-a)/2$ realizes the optimal rank-$D_{\mathrm{pair}}$ approximation to $M_{p^\star}$ in Frobenius norm. For any mixture $q_R$ of $1\le R<D_{\mathrm{pair}}$ product distributions,
\begin{equation}
\label{eq:ey_lower}
\mathcal E(q_R)-\mathcal E(p_W)\ge (D_{\mathrm{pair}}-R)\rho^4>0.
\end{equation}
For any context and product reference, an $M$-channel degree-two head in~\eqref{eq:density} has unfolding rank at most $M\binom{P+3}{2}+1$.
\end{theorem}

The tail sets $(1-\tau)/Z=1/2$, matching the coefficients of $x_r$ and $x_rx_{r'}$ in~\eqref{eq:target_pstar}. At $P=16$, ResidualMoB-64 has rank at most $65$ including its product tail, giving a gap of at least $72\rho^4$ on this target. The same analysis identifies a limit of the construction. For fixed $M$, the rank of a degree-two head grows at most quadratically in $P$, while the target has rank $2^P$. Appendix~\ref{app:rank} derives the bounds and the exact error.

\subsection{Gradient Stabilization by the Product Tail}
\label{sec:grad_geometry}

When signed terms nearly cancel, tiny changes in the coefficients can cause large changes in log-likelihood. The tail limits this sensitivity. Because the distribution is unchanged by rescaling $U$, we study its normalized direction.

\begin{theorem}[Spherical score bound]
\label{thm:grad_geometry}
Fix $\bh$, $p_i\in[\delta,1-\delta]$ with $0<\delta\le 1/2$, $\tau\in[\alpha_{\min},1)$ and $V=U/\|U\|_F$ for $U\ne 0$. On the unit coefficient sphere, the gradient $G=\nabla_{\mathbb S}\ln p_\theta(\bb\mid\bh)$ satisfies
\begin{equation}
\|G\|_F\le\sqrt{\frac{1-\tau}{\tau}}\,\|\bv(\bb)\|_2.
\label{eq:score_bound}
\end{equation}
At $V\bv(\bb)=0$ the gradient vanishes.
\end{theorem}

Without the tail, the score diverges as $\|V\bv\|_2$ approaches zero. With the tail,~\eqref{eq:score_bound} bounds it uniformly for the permitted reference probabilities. Gradients through the network also depend on $1/\|U\|_F$ and the prediction branches' Jacobians. Appendix~\ref{app:score} derives the bound, the zero-tail limit and the local KL geometry.

\subsection{Dual-Parseval Guidance}
\label{sec:cfg}

Classifier-free guidance~\citep{ho2022cfg,sanchez2023cfg} combines a conditional branch $c$ and an unconditional branch $u$. The same token distribution admits many amplitude representations. For example, $U$ and $QU$ give the same squared norm for any orthogonal $Q$. Figure~\ref{fig:method}b illustrates the problem with direct amplitude extrapolation. Both branches predict a fair bit. Flipping the sign of one amplitude preserves these predictions but reverses which outcome extrapolation favors.

Dual-Parseval runs the recursion in Theorem~\ref{thm:parseval} on both branches along the \emph{same sampled prefix}. The branches can have different references and tail weights. For each branch $s\in\{c,u\}$ we first compute the next-bit log odds,
\begin{equation}
\label{eq:dual_logits}
\ell_t^{(s)}(\bb_{<t})=\log W_t^{(s)}(1)-\log W_t^{(s)}(0),
\end{equation}
then combine them and draw $b_t\sim\mathrm{Bernoulli}(r_t)$ at guidance weight $w\in\R$ and temperature $T>0$, with
\begin{equation}
\label{eq:dual_cfg}
r_t=\sigma\!\left(\frac{\ell_t^{(u)}+w(\ell_t^{(c)}-\ell_t^{(u)})}{T}\right).
\end{equation}

For $w>1$ we extrapolate the log odds beyond the conditional branch before applying temperature. Once we draw a bit, both branches retain the state for that outcome. Their next predictions then condition on the same event even when the branches disagree.

\begin{theorem}[Invariance and recovery]
\label{thm:cfg_invariance}
Let $p_c,p_u$ follow~\eqref{eq:density} with full-support references, $Z_c,Z_u>0$ and $\tau_c,\tau_u\in[\alpha_{\min},1)$. For a fixed bit order, the joint law $q_{w,T}$ induced by~\eqref{eq:dual_cfg} is invariant under independent orthogonal transformations $U_s\mapsto Q_sU_s$, $Q_s\in\OM$, $s\in\{c,u\}$. At $T=1$, $w=1$ recovers $p_c$ and $w=0$ recovers $p_u$.
\end{theorem}

Guidance normalizes at each prefix. Outside these recovery settings the bit order can matter, and the joint law generally differs from the globally normalized law proportional to $p_c^{w/T}p_u^{(1-w)/T}$. Appendix~\ref{app:guidance} proves the theorem, gives counterexamples and characterizes how probabilities vary with $w$.

\paragraph{Two guidance rules for ResidualMoB.}
We evaluate the same ResMoB-64 weights with two samplers. \emph{Parameter CFG} extrapolates component and mixture logits directly, assuming aligned components. \emph{Posterior CFG} applies the same bitwise guidance as WalshDeg2. For branch $s$, let $a_r^{(s)}$ be the posterior weight of component $r$ given the prefix and $p_{r,t}^{(s)}(b)$ its probability for bit $b$. Including the tail as component zero gives
\[
 p_s(b_t=b\mid\bb_{<t})=\sum_{r=0}^R a_r^{(s)}p_{r,t}^{(s)}(b).
\]
After guiding by~\eqref{eq:dual_cfg} and drawing $b_t$, we update $a_r^{(s)}\propto a_r^{(s)}p_{r,t}^{(s)}(b_t)$. This $O(Rk)$ rule is invariant to component permutations.

\subsection{Fused Single-Launch Triton Implementation}
\label{sec:triton}
\begin{figure*}[tb]
\centering
\includegraphics[width=\textwidth]{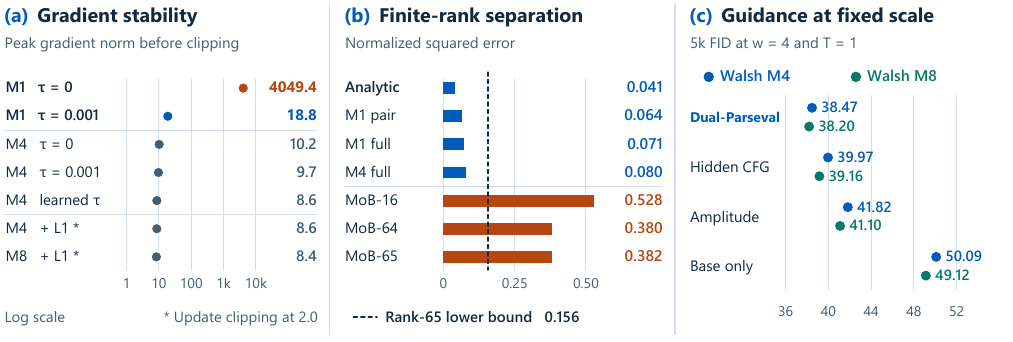}
\caption{\textbf{Stability, expressiveness and guidance.} (a) Peak gradient norms over $1{,}500$ synthetic training steps. Asterisks mark runs with update clipping. (b) Normalized squared error for 16 coupled pairs at $\rho=0.20$. The dashed line is the rank-65 lower bound. (c) ImageNet-100 FID on 5k images from the same DiT-M checkpoints at $w=4$, $T=1$. Amplitude denotes Linear Sphere and Dual-Parseval denotes Exact LogRatio.}
\label{fig:verify}
\end{figure*}

The spatial schedule stays unchanged. Within a token, one head evaluation per branch supplies all coefficients, but the $k$ sequential updates in~\eqref{eq:recurrence} still incur $O(k)$ kernel launches in eager PyTorch. We fuse both recursions into one Triton kernel~\citep{tillet2019triton} (Algorithm~\ref{alg:triton}). Each GPU program samples one token, reuses pairwise row energies for $Z_c$ and $Z_u$ and updates the prefix without external state arrays. Runtime scalars $w$ and $1/T$ support changing schedules without recompilation. Projections and random draws run outside the kernel.

% ============================================================================
\section{Experiments}
\label{sec:experiments}

\subsection{Exactness, Gradient Stability, and Finite-Dimensional Separation}
\label{sec:exp_verify}

\paragraph{Sampler accuracy and invariance.}
We enumerate every token for small $k$ and compute next-bit probabilities by summing over all completions. Across 378 Walsh settings, the largest absolute error is $4.09\times10^{-6}$ for the FP32 Triton kernel. Independent rotations of the two branches preserve the probabilities to comparable precision at 32 bits. Appendix~\ref{app:algorithm} reports the enumeration grid, recovery checks and mixture controls.

\paragraph{Tail-floor gradient stabilization (Theorem~\ref{thm:grad_geometry}).}
A small product tail reduces the peak gradient norm of the single-channel model by $215\times$ in the synthetic stress test (Figure~\ref{fig:verify}a). We see the same stabilization on BitDance-32 Coarse-64 (Table~\ref{tab:app_struct}). Four channels already keep peaks small in both tests with $\tau=0$, consistent with the need for simultaneous cancellation across channels to reach a zero.

\paragraph{Finite-dimensional separation at $k=32, P=16$ (Theorem~\ref{thm:separation}).}
The analytic construction beats the rank-65 lower bound at every tested coupling (Table~\ref{tab:thm2_p16}). Both unrestricted maximum-likelihood fits also beat the bound at $\rho=0.20$ (Figure~\ref{fig:verify}b). At weaker couplings the guaranteed gap shrinks as $\rho^4$ and the unrestricted fits lie above the bound. Table~\ref{tab:separation_full} compares ranks and tail settings.

\begin{table}[tb]
\centering
\caption{\textbf{Separation at $k=32$.} Normalized squared error $\mathcal E$ for the construction, rank-65 bound and fitted heads. The gap is the bound minus the construction error. Only full Walsh fits use Monte Carlo evaluation ($400$k draws).}
\label{tab:thm2_p16}
\vskip 0.06in
\footnotesize
\setlength{\tabcolsep}{1.5pt}
\begin{tabular*}{\columnwidth}{@{\extracolsep{\fill}}lrrr@{}}
\toprule
Model / Bound & $\rho{=}0.05$ & $\rho{=}0.10$ & $\rho{=}0.20$ \\
\midrule
Analytic Walsh & 0.000009 & 0.000579 & 0.040981 \\
Rank-65 lower bound & 0.000459 & 0.007779 & 0.156181 \\
Gap $72\rho^4$ & 0.000450 & 0.007200 & 0.115200 \\
\midrule
Walsh $M{=}1$, pairs & 0.000354 & 0.001491 & 0.063565 \\
Walsh $M{=}1$, full & 0.008617 & 0.012223 & 0.071262 \\
Walsh $M{=}4$, full & 0.020517 & 0.022215 & 0.079918 \\
Mixture $R{=}65$ & 0.025208 & 0.052902 & 0.382093 \\
\bottomrule
\end{tabular*}
\end{table}

\subsection{Jointly Trained \texorpdfstring{$256\times 256$}{256 x 256} Masked Image Generation}
\label{sec:exp_joint}

\paragraph{Setup and evaluation protocol.}
We train each head jointly with a Masked DiT-M on ImageNet-100 for 100 epochs on BitDance-32 or 80 on QLIP-28. BAR and diffusion use the same backbone architecture and tokenizer as the other heads. We compare fixed guidance with settings selected on 2k images, then transfer the selected settings to a shorter sampling schedule (Appendix~\ref{app:joint_controls}).

\begin{table*}[!t]
\centering
\caption{\textbf{Joint training on ImageNet-100.} Each DiT-M uses $32$ outer steps and $5$k generated images against $5$k real images. Fixed FID uses $w=4$ and $T=1$ (unit noise scale for diffusion). Tuned FID and class-stratified IS use each head's selected settings.}
\label{tab:joint_quality}
\vskip 0.06in
\footnotesize
\setlength{\tabcolsep}{3pt}
\begin{tabular*}{\textwidth}{@{\extracolsep{\fill}}llrrrrr@{}}
\toprule
Tokenizer & Head & \shortstack{Head\\params} & \shortstack{50\% mask\\NLL $\downarrow$} & \shortstack{Fixed\\FID $\downarrow$} & \shortstack{Tuned\\FID $\downarrow$} & \shortstack{Tuned\\IS $\uparrow$} \\
\midrule
\multirow{8}{*}{BitDance-32} & IndBCE & 16K & 28.0525 & 66.77 & 30.765 & 57.63{\scriptsize$\pm$1.40} \\
 & BAR-4 & 1.73M & --- & 51.61 & 31.116 & 53.67{\scriptsize$\pm$1.55} \\
 & BAR-8 & 1.73M & --- & 46.85 & 30.913 & 50.83{\scriptsize$\pm$1.00} \\
 & Diffusion-20 & 8.47M & --- & \textbf{36.42} & 28.121 & 57.37{\scriptsize$\pm$1.63} \\
 & ResMoB-64 (Parameter CFG) & 1.63M & 27.6037 & 38.13 & 27.685 & 55.40{\scriptsize$\pm$1.25} \\
 & ResMoB-64 (Posterior CFG) & 1.63M & 27.6037 & 38.18 & 27.356 & \textbf{58.32}{\scriptsize$\pm$1.53} \\
 & Walsh $M{=}4$ & 1.63M & 27.5380 & 38.47 & \textbf{27.272} & 55.97{\scriptsize$\pm$0.99} \\
 & Walsh $M{=}8$ & 2.72M & \textbf{27.5190} & 38.20 & 27.330 & 56.16{\scriptsize$\pm$1.38} \\
\midrule
\multirow{4}{*}{QLIP-28} & IndBCE & 14K & 23.8048 & 136.54 & 48.645 & 31.15{\scriptsize$\pm$1.49} \\
 & ResMoB-64 (Parameter CFG) & 1.49M & \textbf{22.4500} & 61.04 & \textbf{26.940} & \textbf{50.13}{\scriptsize$\pm$2.15} \\
 & ResMoB-64 (Posterior CFG) & 1.49M & \textbf{22.4500} & \textbf{59.86} & 27.314 & 48.53{\scriptsize$\pm$1.34} \\
 & Walsh $M{=}4$ & 1.38M & 22.6888 & 67.75 & 28.578 & 48.61{\scriptsize$\pm$1.67} \\
\bottomrule
\end{tabular*}
\vskip 0.035in
\begin{minipage}{\textwidth}
\footnotesize BAR and diffusion are controlled implementations. Dashes indicate training objectives on a different scale. Within each tokenizer both ResMoB rows use the same weights. IS reports the mean and standard deviation over ten splits.
\end{minipage}
\end{table*}

\begin{figure*}[!t]
\centering
\includegraphics[width=\textwidth]{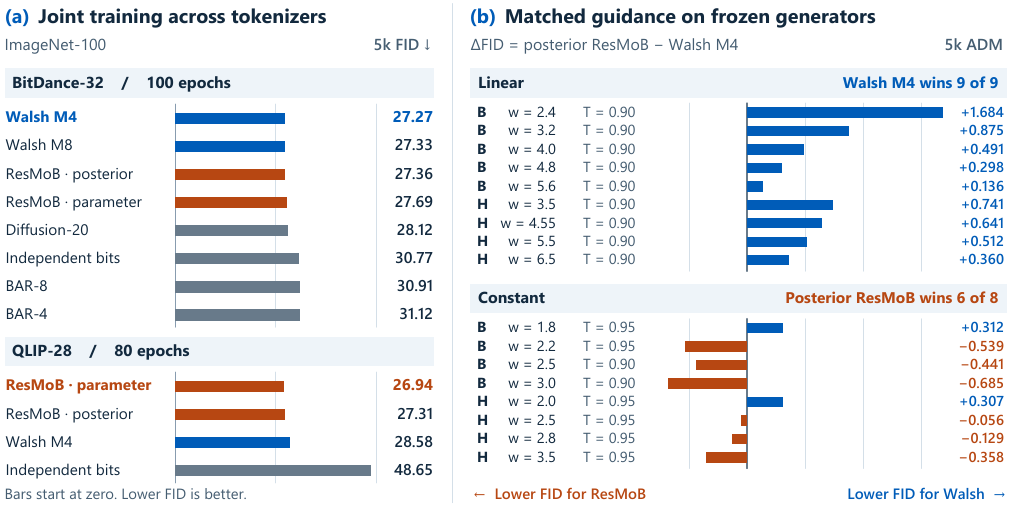}
\caption{\textbf{Head rankings vary with tokenizer and guidance.} (a) ImageNet-100 FID with 5k images, 32 outer steps and separately tuned settings. BAR and diffusion use controlled implementations. (b) Each bar pairs Walsh $M{=}4$ and posterior ResMoB-64 at the same schedule, weight and temperature on frozen B or H (5k ImageNet-1k images, seed $42$). Positive differences favor Walsh.}
\label{fig:joint_and_schedule}
\end{figure*}

\paragraph{Joint prediction on BitDance-32.}
The four-channel head improves both NLL and tuned FID over independent bits, with less than $1\%$ additional generation time at batch size 16 (Tables~\ref{tab:joint_quality} and~\ref{tab:app_dit_latency}). At matched head size it achieves lower NLL than the posterior mixture and similar tuned FID. Controlled diffusion leads at fixed guidance. The posterior mixture leads when transferring the tuned settings to 16 steps (Table~\ref{tab:joint_transfer}).

The likelihood advantage over the mixture is largest when more spatial context is visible (Appendix~\ref{app:joint_controls}). On the same Walsh checkpoints, Dual-Parseval gives the lowest FID of the four guidance rules at fixed guidance strength and temperature (Figure~\ref{fig:verify}c).

\paragraph{What transfers across tokenizers?}
Joint bit prediction improves on independent bits with both tokenizers (Figure~\ref{fig:joint_and_schedule}a). On QLIP-28 the mixture achieves lower NLL and FID than four-channel WalshDeg2 under either mixture guidance rule. Appendix~\ref{app:ablations} reports additional comparisons on CIFAR-10 BSQ.

\subsection{Replacing the Head of a Frozen BitDance Generator}
\label{sec:exp_frozen}

\begin{table*}[!t]
\centering
\caption{\textbf{Frozen BitDance generators on ImageNet-1k.} We report 50k ADM FID and IS at $256\times256$ (seed $42$). NLL measures conditional and unconditional prediction on real ImageNet-100 validation tokens.}
\label{tab:frozen_adm50k}
\vskip 0.06in
\footnotesize
\setlength{\tabcolsep}{2pt}
\begin{tabular*}{\textwidth}{@{\extracolsep{\fill}}llrrrrr@{}}
\toprule
Model & Head & \shortstack{Head\\params} & \shortstack{NLL in bits/token $\downarrow$\\cond. / uncond.} & \shortstack{CFG\\$w/T$} & \shortstack{50k\\FID $\downarrow$} & \shortstack{50k\\IS $\uparrow$} \\
\midrule
\multirow{7}{*}{B} & Diffusion-100 (teacher) & 22.11M & --- & L3.2/1.00 & 1.707 & 294.67{\scriptsize$\pm$5.50} \\
 & Diffusion-20 & 22.11M & --- & L3.2/1.00 & \textbf{1.683} & 293.58{\scriptsize$\pm$4.73} \\
\cmidrule(lr){2-7}
 & IndBCE & 0.62M & 27.3165 / 27.4107 & L5.6/0.90 & 3.823 & 309.88{\scriptsize$\pm$5.04} \\
 & ResMoB-64 (Parameter CFG) & 2.83M & 26.8748 / 26.9706 & L5.6/0.90 & 2.939 & 337.73{\scriptsize$\pm$3.07} \\
 & ResMoB-64 (Posterior CFG) & 2.83M & 26.8748 / 26.9706 & L5.6/0.90 & 3.072 & \textbf{340.09}{\scriptsize$\pm$6.35} \\
 & Walsh $M{=}4$ & 2.84M & 26.7391 / 26.8394 & L4.0/0.90 & 2.727 & 303.95{\scriptsize$\pm$5.26} \\
 & Walsh $M{=}8$ & 4.46M & \textbf{26.7323} / \textbf{26.8320} & L4.0/0.90 & \textbf{2.690} & 309.23{\scriptsize$\pm$5.57} \\
\midrule
\multirow{9}{*}{H} & Diffusion-100 (teacher) & 110.29M & --- & L4.55/1.00 & 1.256 & 304.61{\scriptsize$\pm$4.90} \\
 & Diffusion-20 & 110.29M & --- & L4.55/1.00 & \textbf{1.220} & 304.67{\scriptsize$\pm$5.46} \\
\cmidrule(lr){2-7}
 & IndBCE & 1.35M & 27.3845 / 26.9188 & C3.0/0.95 & 3.408 & 326.54{\scriptsize$\pm$5.54} \\
 & ResMoB-64 (Parameter CFG) & 4.83M & 26.9543 / 26.4866 & C3.0/0.95 & 2.753 & \textbf{355.31}{\scriptsize$\pm$7.06} \\
 & ResMoB-64 (Posterior CFG) & 4.83M & 26.9543 / 26.4866 & C2.5/0.95 & 2.535 & 336.10{\scriptsize$\pm$4.70} \\
 & Walsh $M{=}4$ & 4.83M & 26.8062 / 26.3352 & C2.5/0.95 & 2.633 & 344.03{\scriptsize$\pm$4.11} \\
 & Walsh $M{=}8$ & 7.00M & \textbf{26.8022} / \textbf{26.3295} & C2.5/0.95 & 2.569 & 344.44{\scriptsize$\pm$3.39} \\
 & Walsh $M{=}4$ & 4.83M & 26.8062 / 26.3352 & L6.5/0.90 & 2.357 & 298.01{\scriptsize$\pm$5.98} \\
 & Walsh $M{=}8$ & 7.00M & \textbf{26.8022} / \textbf{26.3295} & L6.5/0.90 & \textbf{2.308} & 297.09{\scriptsize$\pm$3.07} \\
\bottomrule
\end{tabular*}
\vskip 0.035in
\begin{minipage}{\textwidth}
\footnotesize B and H denote BitDance-B and BitDance-H. L and C mark linear and constant guidance, followed by $w$ and $T$. Diffusion uses official weights. Bold FID identifies the best diffusion and distilled head separately. IS variation is across ten splits. Table~\ref{tab:app_distill_replay} gives synthetic validation scores.
\end{minipage}
\end{table*}

\paragraph{Distillation and selection.}
We replace the output heads of the official BitDance-B and H generators~\citep{bitdance2026} while keeping their backbones frozen. Only synthetic trajectories contribute to gradient updates.
\begin{enumerate}
\item \textbf{Training.} For each backbone we sample $60{,}000$ trajectories across all ImageNet-1k classes with the 100-step teacher at $w=1$. We train on $58{,}000$ clean trajectories and reserve the rest for validation.
\item \textbf{Checkpoint selection.} We select by conditional NLL on $5{,}000$ real ImageNet-100 validation images. We match class names and aliases against the torchvision ImageNet-1k category list. Replaying selection on synthetic validation data picks the same epochs for all eight main heads (Table~\ref{tab:app_distill_replay}).
\item \textbf{Sampling calibration.} We tune the guidance schedule, guidance scale $w$ and temperature $T$ on $5$k generated ImageNet-1k images against ADM reference statistics (seed $42$).
\item \textbf{Evaluation.} We generate $50$ images per class ($50$k total, seed $42$) and use ADM-compatible Inception-v3 features with the ImageNet-1k $256\times256$ reference~\citep{dhariwal2021adm,heusel2017fid}. We evaluate the official diffusion weights in the same pipeline.
\end{enumerate}

\begin{figure*}[!t]
\centering
\includegraphics[width=\textwidth]{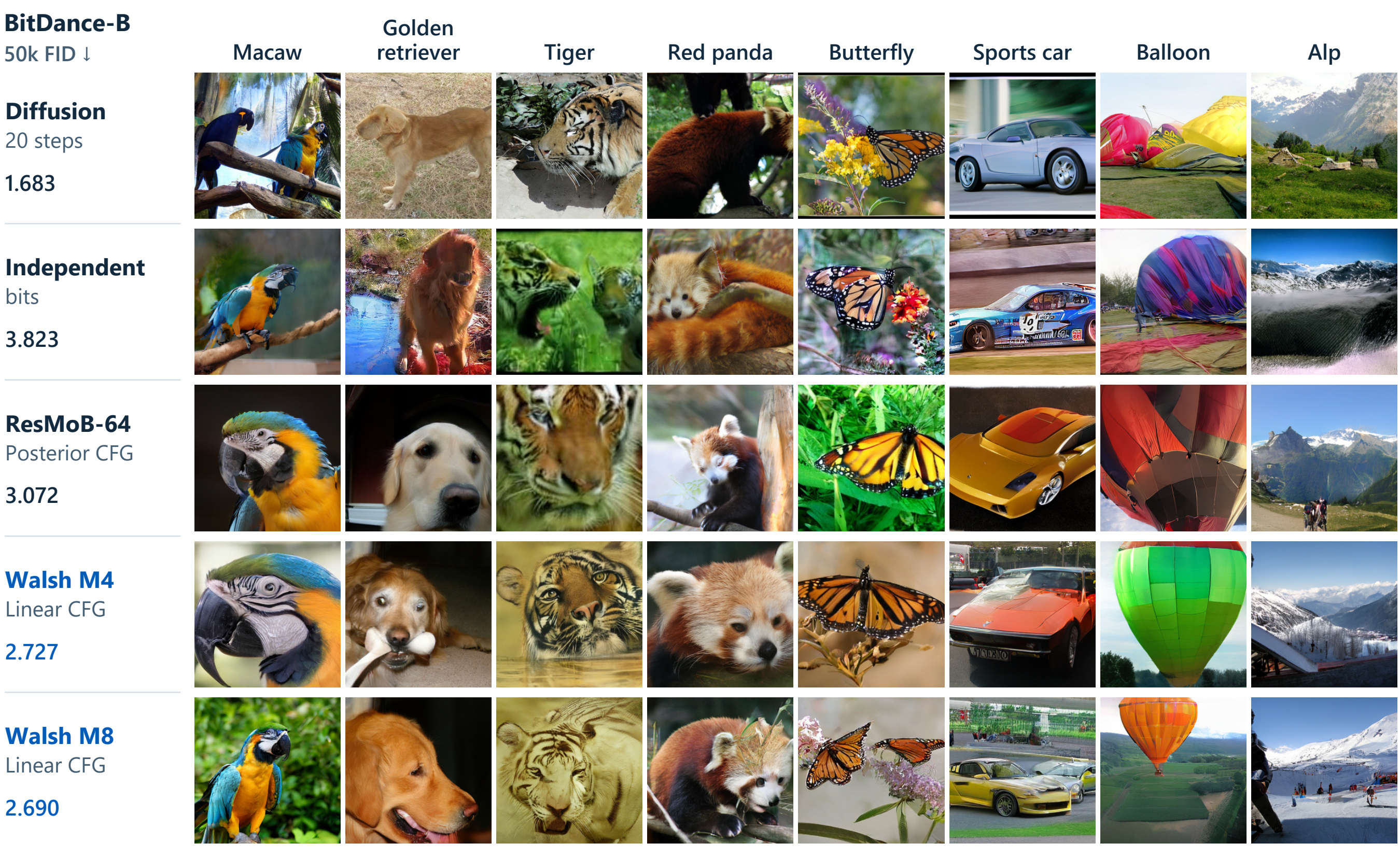}
\caption{\textbf{Class-aligned samples from frozen BitDance-B.} Rows show the same eight classes from 64-class ImageNet-1k preview grids (seed $2026$), with separate noise trajectories. FID labels come from independent 50k evaluations. Figure~\ref{fig:visual_h1x} shows BitDance-H.}
\label{fig:visual_b1x}
\end{figure*}

\paragraph{How much do four channels capture?}
At comparable head sizes, the NLL advantage of four-channel WalshDeg2 over ResMoB-64 widens from jointly trained DiT-M to frozen BitDance-B and then H (Figure~\ref{fig:nll_protocols}b). The gap is larger on H than on B at every matched distillation epoch (Table~\ref{tab:app_paired_traj}). On both, even the first Walsh checkpoint gives lower conditional NLL than the best mixture checkpoint. With separate tuning, four channels achieve lower FID than either mixture sampler and capture most of the gain over independent bits (Table~\ref{tab:frozen_adm50k}, Figures~\ref{fig:visual_b1x} and~\ref{fig:visual_h1x}).

The eight-channel configuration yields a smaller additional FID gain at each matched setting on the frozen generators, with nearly unchanged latency under linear guidance (Table~\ref{tab:latency_e2e}). It also adds a gate and uses a smaller $L_1$ penalty during distillation. In joint training it improves NLL but slightly increases tuned FID.

\paragraph{When does the guidance schedule matter?}
We compare four-channel WalshDeg2 and the posterior mixture at the same guidance strength and temperature (Figure~\ref{fig:joint_and_schedule}b). On the 5k grid (one seed), Walsh achieves lower FID at every linear setting and higher IS across the grid. The mixture leads in FID at six of eight constant settings. On H at 50k, it also leads both Walsh heads at the common constant setting. With separate tuning, linear Walsh guidance gives lower FID and lower IS than the selected mixture.

On a second seed, Dual-Parseval retains its tuned FID advantage over amplitude extrapolation on both backbones (Table~\ref{tab:app_sym_gauge}). Appendix~\ref{app:gate4_extra} also examines sensitivity to class labels.

\subsection{Generation Quality and End-to-End Latency}
\label{sec:exp_latency}

We time each selected configuration on an idle RTX~4090 in one synchronized CUDA event window, from class labels through autoregressive sampling and VAE decoding. We report median time per image after warmup.

\begin{figure*}[!t]
\centering
\includegraphics[width=\textwidth]{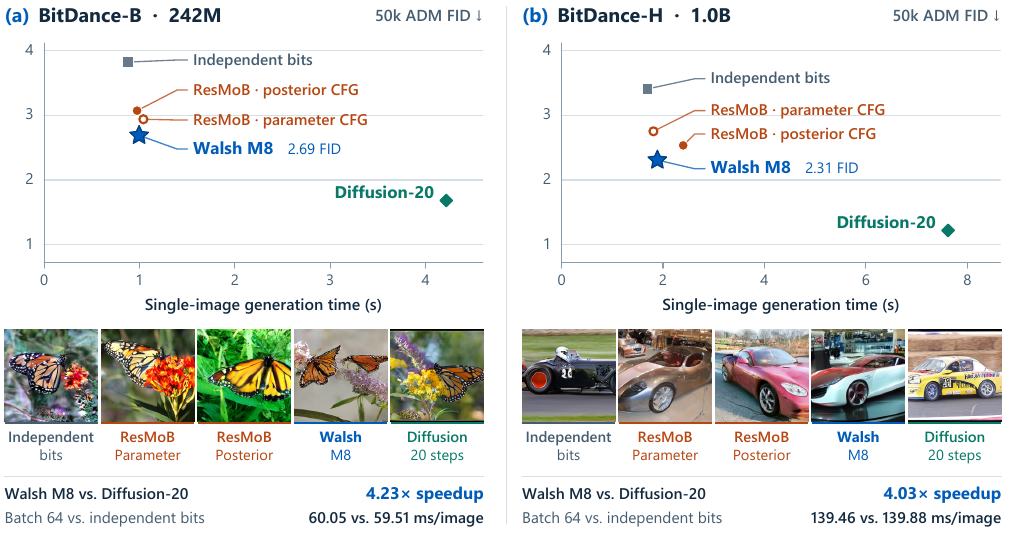}
\caption{\textbf{Generation time and quality on frozen BitDance-B and H.} Points pair 50k ImageNet-1k FID with median single-image time including decoding. Both mixture samplers share weights. We time compiled posterior CFG. The butterfly and sports car samples are class-aligned previews (seed $2026$). The bottom row compares batch-64 time per image with independent prediction.}
\label{fig:pareto}
\end{figure*}

We use 20-step diffusion as the reference because it improves both FID and latency over 100 steps on both backbones (Table~\ref{tab:latency_full}). Both 20-step diffusion and eight-channel WalshDeg2 stay on the measured FID--latency frontier across backbones and batch sizes (Figures~\ref{fig:pareto} and~\ref{fig:frontier_curves}).

\paragraph{The cost of modeling bit dependence.}
On both generators, eight-channel WalshDeg2 improves FID by about one point over independent bits. The added latency is $11.5$--$13.0\%$ for single images and within $1\%$ at batch size 64. Relative to 20-step diffusion it cuts single-image latency roughly fourfold at a cost of about one FID point (Table~\ref{tab:latency_e2e}).

\paragraph{Comparison with compiled posterior mixtures.}
With \texttt{torch.compile} applied to the posterior mixture's bit loop, the mixture is slightly faster for single images on B and Walsh $M=8$ is faster on H. At batch size 64, Walsh gives both lower latency and lower FID on each backbone at the selected settings.

% ============================================================================
\section{Related Work}
\label{sec:related}

\paragraph{Binary visual tokens.}
MAGVIT-v2~\citep{yu2024magvit2}, BSQ-ViT~\citep{zhao2025bsq} and QLIP~\citep{zhao2025qlip} encode image patches as binary tokens without storing $2^k$ embeddings. Infinity~\citep{han2025infinity} predicts bits independently with multi-scale correction. Open-MAGVIT2~\citep{luo2024openmagvit2} predicts groups conditionally, while MaskBit~\citep{weber2024maskbit} and BAR~\citep{bar2026} iteratively reveal groups and bits, respectively. BitDance~\citep{bitdance2026} uses continuous diffusion within each token, building on masked generation and diffusion models~\citep{chang2022maskgit,li2024mar,peebles2023dit}.

\begin{table*}[!t]
\centering
\caption{\textbf{End-to-end cost of generating a $256\times256$ image.} Median milliseconds per image on an RTX~4090, including decoding. Speedups use official 20-step diffusion on the same backbone and batch size. FID is from the 50k evaluations in Table~\ref{tab:frozen_adm50k}.}
\label{tab:latency_e2e}
\vskip 0.06in
\footnotesize
\setlength{\tabcolsep}{3pt}
\begin{tabular*}{\textwidth}{@{\extracolsep{\fill}}llrrrrr@{}}
\toprule
& & & \multicolumn{2}{c}{Time (ms/image) $\downarrow$} & \multicolumn{2}{c}{Speedup $\uparrow$} \\
\cmidrule(lr){4-5}\cmidrule(lr){6-7}
Model & Head & 50k FID $\downarrow$ & Batch 1 & Batch 64 & Batch 1 & Batch 64 \\
\midrule
\multirow{6}{*}{B} & Diffusion-20 & \textbf{1.683} & 4,216.3 & 117.42 & 1.00$\times$ & 1.00$\times$ \\
 & IndBCE & 3.823 & 882.0 & 59.51 & 4.78$\times$ & 1.97$\times$ \\
 & ResMoB-64 (Parameter CFG) & 2.939 & 1,041.3 & 60.05 & 4.05$\times$ & 1.96$\times$ \\
 & ResMoB-64 (Posterior CFG) & 3.072 & 975.5 & 65.54 & 4.32$\times$ & 1.79$\times$ \\
 & Walsh $M{=}4$ & 2.727 & 1,000.1 & 59.75 & 4.22$\times$ & 1.97$\times$ \\
 & Walsh $M{=}8$ & \textbf{2.690} & 996.5 & 60.05 & 4.23$\times$ & 1.96$\times$ \\
\midrule
\multirow{6}{*}{H} & Diffusion-20 & \textbf{1.220} & 7,620.4 & 234.45 & 1.00$\times$ & 1.00$\times$ \\
 & IndBCE & 3.408 & 1,693.7 & 139.88 & 4.50$\times$ & 1.68$\times$ \\
 & ResMoB-64 (Parameter CFG) & 2.753 & 1,811.6 & 139.41 & 4.21$\times$ & 1.68$\times$ \\
 & ResMoB-64 (Posterior CFG) & 2.535 & 2,398.4 & 147.59 & 3.18$\times$ & 1.59$\times$ \\
 & Walsh $M{=}4$ & 2.357 & 1,893.9 & 140.12 & 4.02$\times$ & 1.67$\times$ \\
 & Walsh $M{=}8$ & \textbf{2.308} & 1,889.1 & 139.46 & 4.03$\times$ & 1.68$\times$ \\
\bottomrule
\end{tabular*}
\vskip 0.035in
\begin{minipage}{\textwidth}
\footnotesize Walsh uses linear guidance. Posterior CFG uses a compiled sampler for timing and its eager counterpart for FID. Table~\ref{tab:latency_full} gives the eager timings, isolated head costs and additional diffusion baselines.
\end{minipage}
\end{table*}

\paragraph{Squared densities and probabilistic circuits.}
Born machines~\citep{glasser2019expressive} and Squared Neural Families (SNEFY, \citealt{tsuchida2023snefy}) model probabilities through squared amplitudes. The Squared Families framework~\citep{tsuchida2025squared} covers Gram normalization, scale singularities and Fisher geometry. At fixed $\bh$, WalshDeg2 belongs to this family. The Gram matrix of $\bv(\bb;\bh)$ under $\mu_{\bh}$ is $I_D$, so $Z=\operatorname{tr}(U^\top U)$. Stacking $\sqrt{(1-\tau)/Z}\,U$ above $\sqrt{\tau}\,\mathbf{e}_\emptyset^\top$ incorporates the product tail in the same squared norm.

Related probabilistic circuits use subtractive mixtures~\citep{loconte2024subtractive}, sums of squares~\citep{loconte2025sos} and orthonormalization for tractable marginalization~\citep{loconte2026square}. \citet{wang2025monotone} show that monotone and squared structured circuits can have incomparable expressiveness.

In language models, MTPC~\citep{grivas2026mtpc} uses circuits to predict multiple bytes jointly, and Codpula~\citep{shao2026codpula} uses context-dependent copulas for exact conditional inference in parallel diffusion.

Our contribution is to specialize squared densities to visual tokens with a learned product reference. The degree-two Walsh basis lets us sum over unobserved bits by Parseval's identity, giving an $O(Mk^2)$ sampler. Running two recursions on the same prefix yields guidance invariant to independent rotations of the two channel spaces.

% ============================================================================
\section{Limitations and Conclusion}
\label{sec:conclusion}

\paragraph{Limitations.}
On QLIP-28, WalshDeg2 improves on independent bits, while ResMoB-64 achieves lower NLL and FID than the four-channel head. Our ImageNet-1k comparisons use frozen backbones and one sampling seed for the 50k evaluations. Joint training at this scale would test how backbone adaptation affects the ranking.

\paragraph{Conclusion.}
The two fair bits in Figure~\ref{fig:motivation_nll} illustrate how multiplying exact marginals can underestimate common tokens. At the parameter budget of a Bernoulli mixture, four Walsh channels recover most of the bit-autoregressive likelihood gain on both Imagenette contexts. On BitDance-B and H, exact prefix sampling keeps batched generation cost close to independent prediction.

% ============================================================================
\section*{Impact Statement}
\pdfbookmark[1]{Impact Statement}{impact}
Faster visual generation can reduce the cost of creative and accessibility tools. It also lowers the cost of producing deceptive images at scale. Distilled heads can inherit biases from their teachers.

\section*{AI Disclosure Statement}
\pdfbookmark[1]{AI Disclosure Statement}{ai-disclosure}
We used generative AI to prototype software, check derivations and proofs, generate figures, and draft and edit the manuscript.
We independently verified all AI-assisted work, tested the code in our experiments, and take full responsibility for the paper and its artifacts.

\pdfbookmark[1]{References}{references}
\bibliography{references}

\begin{thebibliography}{29}
\providecommand{\natexlab}[1]{#1}
\providecommand{\url}[1]{\texttt{#1}}
\expandafter\ifx\csname urlstyle\endcsname\relax
  \providecommand{\doi}[1]{doi: #1}\else
  \providecommand{\doi}{doi: \begingroup \urlstyle{rm}\Url}\fi

\bibitem[Ai et~al.(2026)Ai, Han, Zhuang, Mao, Hu, Yang, Yang, Wang, Huang, Yue,
  and Chen]{bitdance2026}
Ai, Y., Han, J., Zhuang, S., Mao, W., Hu, X., Yang, Z., Yang, Z., Wang, Y.,
  Huang, H., Yue, X., and Chen, H.
\newblock {BitDance}: Scaling autoregressive generative models with binary
  tokens.
\newblock \emph{arXiv preprint arXiv:2602.14041}, 2026.

\bibitem[Chang et~al.(2022)Chang, Zhang, Jiang, Liu, and
  Freeman]{chang2022maskgit}
Chang, H., Zhang, H., Jiang, L., Liu, C., and Freeman, W.~T.
\newblock {MaskGIT}: Masked generative image transformer.
\newblock In \emph{Proceedings of the IEEE/CVF Conference on Computer Vision
  and Pattern Recognition (CVPR)}, 2022.

\bibitem[Dhariwal \& Nichol(2021)Dhariwal and Nichol]{dhariwal2021adm}
Dhariwal, P. and Nichol, A.
\newblock Diffusion models beat {GANs} on image synthesis.
\newblock In \emph{Advances in Neural Information Processing Systems
  (NeurIPS)}, 2021.

\bibitem[Freeman \& Tukey(1950)Freeman and Tukey]{freeman1950transformations}
Freeman, M.~F. and Tukey, J.~W.
\newblock Transformations related to the angular and the square root.
\newblock \emph{The Annals of Mathematical Statistics}, 21\penalty0
  (4):\penalty0 607--611, 1950.

\bibitem[Glasser et~al.(2019)Glasser, Sweke, Pancotti, Eisert, and
  Cirac]{glasser2019expressive}
Glasser, I., Sweke, R., Pancotti, N., Eisert, J., and Cirac, I.
\newblock Expressive power of tensor-network factorizations for probabilistic
  modeling.
\newblock In \emph{Advances in Neural Information Processing Systems
  (NeurIPS)}, 2019.

\bibitem[Grivas et~al.(2026)Grivas, Loconte, Van~Krieken, Nawrot, Zhao,
  Wielewski, Minervini, Ponti, and Vergari]{grivas2026mtpc}
Grivas, A., Loconte, L., Van~Krieken, E., Nawrot, P., Zhao, Y., Wielewski, E.,
  Minervini, P., Ponti, E., and Vergari, A.
\newblock Fast and expressive multi-byte prediction with probabilistic
  circuits.
\newblock In \emph{Proceedings of the 43rd International Conference on Machine
  Learning (ICML)}, volume 306 of \emph{Proceedings of Machine Learning
  Research}, pp.\  36671--36704, 2026.

\bibitem[Han et~al.(2025)Han, Liu, Jiang, Yan, Zhang, Yuan, Peng, and
  Liu]{han2025infinity}
Han, J., Liu, J., Jiang, Y., Yan, B., Zhang, Y., Yuan, Z., Peng, B., and Liu,
  X.
\newblock {Infinity}: Scaling bitwise autoregressive modeling for
  high-resolution image synthesis.
\newblock In \emph{Proceedings of the IEEE/CVF Conference on Computer Vision
  and Pattern Recognition (CVPR)}, 2025.

\bibitem[Heusel et~al.(2017)Heusel, Ramsauer, Unterthiner, Nessler, and
  Hochreiter]{heusel2017fid}
Heusel, M., Ramsauer, H., Unterthiner, T., Nessler, B., and Hochreiter, S.
\newblock {GANs} trained by a two time-scale update rule converge to a local
  {Nash} equilibrium.
\newblock In \emph{Advances in Neural Information Processing Systems
  (NeurIPS)}, 2017.

\bibitem[Ho \& Salimans(2022)Ho and Salimans]{ho2022cfg}
Ho, J. and Salimans, T.
\newblock Classifier-free diffusion guidance.
\newblock \emph{arXiv preprint arXiv:2207.12598}, 2022.

\bibitem[Li et~al.(2024)Li, Tian, Li, Deng, and He]{li2024mar}
Li, T., Tian, Y., Li, H., Deng, M., and He, K.
\newblock Autoregressive image generation without vector quantization.
\newblock In \emph{Advances in Neural Information Processing Systems
  (NeurIPS)}, 2024.

\bibitem[Loconte et~al.(2024)Loconte, Sladek, Mengel, Trapp, Solin, Gillis, and
  Vergari]{loconte2024subtractive}
Loconte, L., Sladek, A.~M., Mengel, S., Trapp, M., Solin, A., Gillis, N., and
  Vergari, A.
\newblock Subtractive mixture models via squaring: Representation and learning.
\newblock In \emph{International Conference on Learning Representations
  (ICLR)}, 2024.

\bibitem[Loconte et~al.(2025)Loconte, Mengel, and Vergari]{loconte2025sos}
Loconte, L., Mengel, S., and Vergari, A.
\newblock Sum of squares circuits.
\newblock In \emph{Proceedings of the AAAI Conference on Artificial
  Intelligence (AAAI)}, volume~39, pp.\  19077--19085, 2025.

\bibitem[Loconte et~al.(2026)Loconte, Javaloy, and Vergari]{loconte2026square}
Loconte, L., Javaloy, A., and Vergari, A.
\newblock How to square tensor networks and circuits without squaring them.
\newblock In \emph{International Conference on Learning Representations
  (ICLR)}, 2026.

\bibitem[Lopez-Paz \& Oquab(2017)Lopez-Paz and Oquab]{lopezpaz2017c2st}
Lopez-Paz, D. and Oquab, M.
\newblock Revisiting classifier two-sample tests.
\newblock In \emph{International Conference on Learning Representations
  (ICLR)}, 2017.

\bibitem[Luo et~al.(2024)Luo, Shi, Ge, Yang, Wang, and
  Shan]{luo2024openmagvit2}
Luo, Z., Shi, F., Ge, Y., Yang, Y., Wang, L., and Shan, Y.
\newblock {Open-MAGVIT2}: An open-source project toward democratizing
  auto-regressive visual generation.
\newblock \emph{arXiv preprint arXiv:2409.04410}, 2024.

\bibitem[O'Donnell(2014)]{odonnell2014analysis}
O'Donnell, R.
\newblock \emph{Analysis of {B}oolean Functions}.
\newblock Cambridge University Press, 2014.

\bibitem[Peebles \& Xie(2023)Peebles and Xie]{peebles2023dit}
Peebles, W. and Xie, S.
\newblock Scalable diffusion models with transformers.
\newblock In \emph{Proceedings of the IEEE/CVF International Conference on
  Computer Vision (ICCV)}, 2023.

\bibitem[Salimans et~al.(2016)Salimans, Goodfellow, Zaremba, Cheung, Radford,
  and Chen]{salimans2016is}
Salimans, T., Goodfellow, I., Zaremba, W., Cheung, V., Radford, A., and Chen,
  X.
\newblock Improved techniques for training {GANs}.
\newblock In \emph{Advances in Neural Information Processing Systems
  (NeurIPS)}, 2016.

\bibitem[Sanchez et~al.(2023)Sanchez, Fan, Spangher, Levi, Ammanamanchi, and
  Biderman]{sanchez2023cfg}
Sanchez, G., Fan, H., Spangher, A., Levi, E., Ammanamanchi, P.~S., and
  Biderman, S.
\newblock Stay on topic with classifier-free guidance.
\newblock \emph{arXiv preprint arXiv:2306.17806}, 2023.

\bibitem[Shao et~al.(2026)Shao, Li, Zhao, Lian, Van~den Broeck, Zeng, and
  Liu]{shao2026codpula}
Shao, Z., Li, I., Zhao, H., Lian, K., Van~den Broeck, G., Zeng, Z., and Liu, A.
\newblock Learning to couple: Context-adaptive joint denoising for diffusion
  language models.
\newblock \emph{arXiv preprint arXiv:2610.25723}, 2026.

\bibitem[Tillet et~al.(2019)Tillet, Kung, and Cox]{tillet2019triton}
Tillet, P., Kung, H.-T., and Cox, D.
\newblock {Triton}: An intermediate language and compiler for tiled neural
  network computations.
\newblock In \emph{Proceedings of the 3rd ACM SIGPLAN International Workshop on
  Machine Learning and Programming Languages (MAPL)}, pp.\  10--19, 2019.

\bibitem[Tsuchida et~al.(2023)Tsuchida, Ong, and Sejdinovic]{tsuchida2023snefy}
Tsuchida, R., Ong, C.~S., and Sejdinovic, D.
\newblock Squared neural families: A new class of tractable density models.
\newblock In \emph{Advances in Neural Information Processing Systems
  (NeurIPS)}, 2023.

\bibitem[Tsuchida et~al.(2025)Tsuchida, Liu, Ong, and
  Sejdinovic]{tsuchida2025squared}
Tsuchida, R., Liu, J., Ong, C.~S., and Sejdinovic, D.
\newblock Squared families: Searching beyond regular probability models.
\newblock \emph{arXiv preprint arXiv:2503.21128}, 2025.

\bibitem[Wang \& Van~den Broeck(2025)Wang and Van~den Broeck]{wang2025monotone}
Wang, B. and Van~den Broeck, G.
\newblock On the relationship between monotone and squared probabilistic
  circuits.
\newblock In \emph{Proceedings of the AAAI Conference on Artificial
  Intelligence (AAAI)}, volume~39, pp.\  21026--21034, 2025.

\bibitem[Weber et~al.(2024)Weber, Yu, Yu, Deng, Shen, Cremers, and
  Chen]{weber2024maskbit}
Weber, M., Yu, L., Yu, Q., Deng, X., Shen, X., Cremers, D., and Chen, L.-C.
\newblock {MaskBit}: Embedding-free image generation via bit tokens.
\newblock \emph{Transactions on Machine Learning Research (TMLR)}, 2024.

\bibitem[Yu et~al.(2024)Yu, Lezama, Gundavarapu, Versari, Sohn, Minnen, Cheng,
  Birodkar, Gupta, Gu, Hauptmann, Gong, Yang, Essa, Ross, and
  Jiang]{yu2024magvit2}
Yu, L., Lezama, J., Gundavarapu, N.~B., Versari, L., Sohn, K., Minnen, D.,
  Cheng, Y., Birodkar, V., Gupta, A., Gu, X., Hauptmann, A.~G., Gong, B., Yang,
  M.-H., Essa, I., Ross, D.~A., and Jiang, L.
\newblock Language model beats diffusion---tokenizer is key to visual
  generation.
\newblock In \emph{International Conference on Learning Representations
  (ICLR)}, 2024.

\bibitem[Yu et~al.(2026)Yu, Liu, He, Zhang, Liu, Chen, and Chen]{bar2026}
Yu, Q., Liu, Q., He, J., Zhang, X., Liu, Y., Chen, L.-C., and Chen, X.
\newblock Autoregressive image generation with masked bit modeling.
\newblock In \emph{Proceedings of the 43rd International Conference on Machine
  Learning (ICML)}, volume 306 of \emph{Proceedings of Machine Learning
  Research}, pp.\  150600--150616, 2026.

\bibitem[Zhao et~al.(2025{\natexlab{a}})Zhao, Xiong, and
  Kr{\"a}henb{\"u}hl]{zhao2025bsq}
Zhao, Y., Xiong, Y., and Kr{\"a}henb{\"u}hl, P.
\newblock Image and video tokenization with binary spherical quantization.
\newblock In \emph{International Conference on Learning Representations
  (ICLR)}, 2025{\natexlab{a}}.

\bibitem[Zhao et~al.(2025{\natexlab{b}})Zhao, Xue, Reed, Fan, Zhu, Kautz, Yu,
  Kr{\"a}henb{\"u}hl, and Huang]{zhao2025qlip}
Zhao, Y., Xue, F., Reed, S., Fan, L., Zhu, Y., Kautz, J., Yu, Z.,
  Kr{\"a}henb{\"u}hl, P., and Huang, D.-A.
\newblock {QLIP}: Text-aligned visual tokenization unifies auto-regressive
  multimodal understanding and generation.
\newblock \emph{arXiv preprint arXiv:2502.05178}, 2025{\natexlab{b}}.

\end{thebibliography}
\bibliographystyle{icml2027}

%%%%%%%%%%%%%%%%%%%%%%%%%%%%%%%%%%%%%%%%%%%%%%%%%%%%%%%%%%%%%%%%%%%%%%%%%%%%%%%
% APPENDIX
%%%%%%%%%%%%%%%%%%%%%%%%%%%%%%%%%%%%%%%%%%%%%%%%%%%%%%%%%%%%%%%%%%%%%%%%%%%%%%%
\newpage
\appendix
\onecolumn

% ============================================================================
\section{Proofs and Additional Properties}
\label{app:proofs}

\subsection{Reference Measure and Proof of Proposition~\ref{prop:uniform_ceiling}}
\label{app:ceiling}

\paragraph{Parameterization.}
Two parallel MLPs of the form LayerNorm $\to$ Linear $\to$ GELU $\to$ Dropout $\to$ Linear predict logits and $MD$ coefficients. Set $\ell_i=8\tanh(f_i(\bh)/8)$, $p_i=\operatorname{clip}(\sigma(\ell_i),\delta,1-\delta)$ and $\mu_{\bh}(\bb)=\prod_i p_i^{b_i}(1-p_i)^{1-b_i}$. Since $\sigma(-8)\simeq3.35\times10^{-4}>\delta=10^{-6}$, the soft clamp already keeps $p_i$ inside the clipping interval. The tail gate $\tau=\alpha_{\min}+(1-\alpha_{\min})\sigma(\mathbf w_\tau^\top\bh+b_\tau)$ starts at $\tau_0\simeq0.0484$ with $\mathbf w_\tau=0$, $b_\tau=-3$ and $\alpha_{\min}=10^{-3}$.

\paragraph{Degree of the correction.}
Equation~\eqref{eq:basis} and $b_i^2=b_i$ give $z_i^2=1+(1-2p_i)z_i/\sqrt{p_i(1-p_i)}$. Reducing repeated indices in each $z_Sz_T$ with $|S|,|T|\le2$ bounds the Walsh degree of $p_\theta/\mu_{\bh}$ by $\min(4,k)$. Its coefficients are constrained by the squared form. The log density can have higher degree.

\paragraph{Two fair bits.}
Under $\mu_0$, $\psi=1-x_1x_2/2$ gives $\psi^2=5/4-x_1x_2$ and $Z=5/4$. Thus $p_\theta/\mu_0=(3/4)(5/4-x_1x_2)/(5/4)+1/4=1-0.6x_1x_2$. Unequal pairs have mass $0.4$ each and equal pairs $0.1$ each. A two-component mixture can choose $b_1$ uniformly and set $b_2=1-b_1$ with probability $0.8$ in each component.

\paragraph{Uniform-reference ceiling.}
Since $p_i=1/2$, $z_i=2b_i-1$ and $z_S^2=1$, we have $\|\bv\|_2^2=D$. Cauchy--Schwarz gives $\|U\bv\|_2^2=\sum_m(\bu_m^\top\bv)^2\le\sum_m\|\bu_m\|_2^2\|\bv\|_2^2=DZ$. Substitution in~\eqref{eq:density} yields $p_\theta(\bb\mid\bh)\le 2^{-k}[(1-\tau)D+\tau]\le2^{-k}D$ since $D\ge1$ and $\tau\in[0,1]$. Taking $-\log_2$ gives the stated NLL floor, with $-\log_2 0=+\infty$. \qed

\subsection{Proof of Theorem~\ref{thm:parseval} (Normalization and Prefix Sampling)}
\label{app:prefix}

\paragraph{Normalization.}
Fix $\bh$ and write $\mu=\mu_{\bh}$. Under $\mu_i$, the two values of $z_i$ are $\sqrt{(1-p_i)/p_i}$ at $b_i=1$ and $-\sqrt{p_i/(1-p_i)}$ at $b_i=0$. Consequently $\E_{\mu_i}z_i=0$ and $\E_{\mu_i}z_i^2=1$. In $\E_\mu[z_S z_T]$ the factors separate across bits. If $S\ne T$, at least one index in $S\triangle T$ occurs once and contributes zero. If $S=T$, every factor has expectation one. The $2^k$ characters therefore form an orthonormal basis on the full-support cube. Restricting to $|S|\le 2$ gives $\E_\mu[\bv\bv^\top]=I_D$, so $\E_\mu\|U\bv\|_2^2=\operatorname{tr}(U\E_\mu[\bv\bv^\top]U^\top)=\|U\|_F^2=Z$. Summing~\eqref{eq:density} gives $(1-\tau)Z/Z+\tau=1$.

\paragraph{State after fixing a prefix.}
We show by induction that for $t=0,\ldots,k$ the remaining polynomial in channel $m$ is
\[
\psi_m(\bb_{\le t}, \bb_{>t}) = c_m^{(t)} + \sum_{j=t+1}^k a_{m,j}^{(t)} z_j(b_j) + \sum_{t < i < j \le k} u_{m,ij} z_i(b_i) z_j(b_j).
\]
The initial state gives the original polynomial at $t=0$. For the induction step, fixing $b_t=b$ turns $a_{m,t}^{(t-1)}z_t(b)$ into a constant and each $u_{m,tj}z_t(b)z_j$ with $j>t$ into a linear term in $z_j$. The other pairs retain their coefficients. Collecting terms yields exactly~\eqref{eq:recurrence}.

\paragraph{Marginalization.}
Under the suffix product law $\mu_{>t}$, the family $\{1\}\cup\{z_j:t<j\le k\}\cup\{z_i z_j:t<i<j\le k\}$ is orthonormal. Parseval's identity gives
\[
\E_{\mu_{>t}}\!\left[\|\psi(\bb_{<t}, b, \bb_{>t})\|_2^2\right] = \sum_{m=1}^M \!\left[(c_m^{(t)}(b))^2 + \sum_{j=t+1}^k (a_{m,j}^{(t)}(b))^2 + R_{m,t}\right] = S_t(b),
\]
where $R_{m,t} = \sum_{t<i<j\le k} u_{m,ij}^2$ ($R_{m,k} = 0$, empty sums equal $0$). Summing~\eqref{eq:density} over all suffixes $\bb_{>t}$ therefore yields the exact prefix marginal
\[
p_\theta(\bb_{<t}, b_t = b) = \mu_{<t}(\bb_{<t})\,\mu_t(b)\!\left[(1-\tau)\frac{S_t(b)}{Z} + \tau\right].
\]
Normalizing over $b$ cancels the common factor $\mu_{<t}(\bb_{<t})/Z$ and yields~\eqref{eq:exact_cond}. Iterating these conditionals gives the joint law by the chain rule.

\paragraph{Tail posterior and zero-energy prefixes.}
Let $S_{t-1}$ denote the squared amplitude averaged over all completions of the realized prefix, with $S_0=Z$. Conditioning on the next bit under $\mu$ gives $S_{t-1}=\sum_b\mu_t(b)S_t(b)$. Hence the sum of the two weights and the posterior probability of the tail are
\[
W_t(0)+W_t(1)=(1-\tau)S_{t-1}+\tau Z,\qquad
\tau_{<t}=\frac{\tau\mu_{<t}(\bb_{<t})}{p_\theta(\bb_{<t})}
=\frac{\tau Z}{(1-\tau)S_{t-1}+\tau Z}.
\]
For $S_{t-1}>0$, the resulting law is
\[
p_\theta(b_t=b\mid\bb_{<t})=(1-\tau_{<t})\frac{\mu_t(b)S_t(b)}{S_{t-1}}+\tau_{<t}\mu_t(b).
\]
If $S_{t-1}=0$, both child energies vanish by nonnegativity and full support. For $\tau>0$ the posterior tail weight is one and the next-bit law is $\mu_t$. At $\tau=0$ such a prefix has probability zero. At $\tau=1$ the model is the reference.

Computing $r_{m,i}=\sum_{j>i}u_{m,ij}^2$ and reverse sums $R_{m,t}=\sum_{i>t}r_{m,i}$ costs $O(Mk^2)$. Evaluating and retaining the state costs $O(M(1+k-t))$ at position $t$. Summing over positions gives $O(Mk^2)$ arithmetic using only the original network outputs. \qed

\paragraph{Two-bit posterior example.}
For $\psi=(2,2,0,1)$ in lexicographic order, $\mu_0=1/4$ and $\tau=1/2$, we have $Z=9/4$ and $p_\theta=(25,25,9,13)/72$. Given $b_1=1$, the mean energy is $S_1=1/2$, so $\tau_{<2}=9/11$. The amplitude component puts all its conditional mass on $b_2=1$. Mixing gives $2/11+(9/11)/2=13/22$, whereas using $\tau=1/2$ again gives $1/2+1/4=3/4$.

\subsection{Proof of Theorem~\ref{thm:separation} (Separation and Rank Limit)}
\label{app:rank}
With $x_r=s_{2r-1}s_{2r}$, the target expands as $p^\star/\mu_0=\prod_{r=1}^P(1-\rho x_r)=\sum_{J\subseteq[P]}(-\rho)^{|J|}\prod_{r\in J}x_r$.
\paragraph{Spectrum and mixture lower bound.}
The odd--even unfolding factors as $M_{p^\star}=2^{-2P}A_\rho^{\otimes P}$, where the $2\times2$ matrix $A_\rho$ has diagonal entries $1-\rho$ and off-diagonal entries $1+\rho$. Its eigenvalues are $2$ and $-2\rho$. Thus $M_{p^\star}$ has singular values $2^{-P}\rho^j$, each with multiplicity $\binom Pj$, $0\le j\le P$. Each product law separates into an odd-bit factor and an even-bit factor, so its unfolding has rank one. Thus $q_R(\bs)=\sum_{c=1}^R\pi_c\prod_i q_{c,i}(s_i)$ with nonnegative weights summing to one satisfies $\operatorname{rank}(M_{q_R})\le R$.

Since $0<\rho<1$, the largest $D_{\mathrm{pair}}$ singular values come from $j=0,1,2$. Each of their squared values is at least $2^{-2P}\rho^4$. By the Eckart--Young--Mirsky theorem the optimal squared error at rank $D_{\mathrm{pair}}$, scaled by $2^{2P}$, is the tail sum $E_{\ge 3}$ below. Any smaller rank $R$ discards at least $D_{\mathrm{pair}}-R$ further terms, giving
\[
\mathcal E(q_R)\ge E_{\ge 3}+(D_{\mathrm{pair}}-R)\rho^4,\qquad
E_{\ge 3}=\sum_{j=3}^P\binom Pj\rho^{2j}
\le\sum_{j=3}^\infty \frac{a^j}{j!}\le\frac{e^a a^3}{6}.
\]
The last inequalities use $\binom Pj\le P^j/j!$ and $(m+3)!\ge 6m!$.

\paragraph{Attaining the optimal truncation.}
With one channel and $\mu=\mu_0$, choose $\psi=1-\rho\sum_r x_r$ and $\tau=(1-a)/2$. This uses $P+1$ nonzero coefficients. The hypothesis $0<a<1-2\alpha_{\min}$ ensures $\alpha_{\min}<\tau<1/2$. Orthonormality gives $Z=1+P\rho^2=1+a$, hence $(1-\tau)/Z=1/2$. Using $x_r^2=1$ and substituting into~\eqref{eq:density},
\begin{align*}
 \psi^2 &= (1+a)-2\rho\sum_r x_r+2\rho^2\sum_{r<r'}x_r x_{r'},\\
 p_W/\mu_0 &= \tfrac12\psi^2+\tfrac12(1-a)=1-\rho\sum_r x_r+\rho^2\sum_{r<r'}x_r x_{r'}.
\end{align*}
Each retained term $\prod_{r\in J}x_r$ factors into the odd and even Walsh characters indexed by $J$. The two character families are orthogonal on their respective cubes, and every retained coefficient is nonzero. This gives rank exactly $D_{\mathrm{pair}}$. The retained coefficients agree with the target for $|J|\le 2$. Parseval gives $\mathcal E(p_W)=\E_{\mu_0}[(p^\star/\mu_0-p_W/\mu_0)^2]=E_{\ge 3}$, attaining the optimal error and proving~\eqref{eq:ey_lower}. Since $p_W\ge\tau\mu_0>0$, using $\ln u\le u-1$ and the unit mass of both distributions gives, in nats,
\[
\KL(p^\star \| p_W) \le \sum_{\bs} \frac{(p^\star(\bs) - p_W(\bs))^2}{p_W(\bs)} \le \frac{2^{2P}}{\tau}\sum_{\bs} (p^\star(\bs) - p_W(\bs))^2 = \frac{E_{\ge 3}}{\tau}.
\]

\paragraph{Rank limit of the full family.}
For a fixed $\bh$, split a channel into odd-only, even-only and cross terms, assigning its constant to the odd-only term,
\[
\psi_m(\bb) = f_m(\bb_{\mathrm{odd}}) + g_m(\bb_{\mathrm{even}}) + \sum_{r=1}^P z_{2r-1}(b_{2r-1})\,h_{m,r}(\bb_{\mathrm{even}}),
\]
where $h_{m,r}=\sum_{r'=1}^P u_{m,2r-1,2r'} z_{2r'}$ using $u_{m,ij}=u_{m,ji}$ when $i>j$. Thus $M_{\psi_m}=\sum_{\ell=1}^{P+2}\mathbf a_\ell\mathbf b_\ell^\top$ is a sum of at most $P+2$ rank-one matrices. Its entrywise square is
\[
 M_{\psi_m}\circ M_{\psi_m}
 =\sum_{1\le\ell\le\ell'\le P+2}
 (2-\mathbf 1[\ell=\ell'])(\mathbf a_\ell\circ\mathbf a_{\ell'})(\mathbf b_\ell\circ\mathbf b_{\ell'})^\top.
\]
Each summand has rank at most one, so the squared channel has rank at most $\binom{P+3}{2}$. Multiplying by the product reference scales rows and columns. Summing $M$ channels and adding the rank-one tail thus gives $\operatorname{rank}(M_{p_\theta})\le M\binom{P+3}{2}+1$. \qed

\paragraph{Scope of the construction.}
Flipping the even spins gives positive correlations with the same singular values. At $P=16$ the rank bound is $685$ with four channels and $1{,}369$ with eight, while the target has rank $2^{16}$ for $\rho>0$. At $\rho=1$, outside the separation hypothesis, the degree-$P$ amplitude $\prod_{r=1}^P\big[(s_{2r-1}-s_{2r})/\sqrt{2}\big]$ with $\tau=0$ represents the target exactly under $\mu_0$, since each squared factor equals $1-x_r$.

\subsection{Proof of Theorem~\ref{thm:grad_geometry} and Local Geometry}
\label{app:score}

\paragraph{Projection onto the coefficient sphere.}
Fix $\bh$, $\mu_{\bh}$, and $\tau \in [\alpha_{\min}, 1)$. Write $V=U/\|U\|_F$ and $\bv=\bv(\bb)$. On the unit sphere $\mathbb{S}^{MD-1}$, the log-likelihood up to a constant is $f(V) = \ln((1-\tau)\|V\bv\|_2^2 + \tau)$ with $\by = V\bv$ and $q = \|\by\|_2^2$. The ambient Euclidean gradient is $\nabla_V f = \frac{2(1-\tau)}{(1-\tau)q+\tau}\by\bv^\top$. Since $\langle \by\bv^\top, V\rangle = \by^\top V\bv = q$, the orthogonal projection onto $T_V\mathbb{S}^{MD-1}$ is $G = \nabla_V f - \langle \nabla_V f, V\rangle V = \frac{2(1-\tau)}{(1-\tau)q+\tau}(\by\bv^\top - qV)$. Computing its squared Frobenius norm using $\|V\|_F^2 = 1$ gives
\[
\|\by\bv^\top - qV\|_F^2 = \|\by\|_2^2\|\bv\|_2^2 - 2q\langle \by\bv^\top, V\rangle + q^2\|V\|_F^2 = q(\|\bv\|_2^2 - q).
\]
Hence $\|G\|_F = \frac{2(1-\tau)\sqrt{q(\|\bv\|_2^2 - q)}}{(1-\tau)q + \tau}$. If $q=0$ and $\tau > 0$, then $\by = 0$ and $G = 0$. If $q > 0$, AM--GM yields $(1-\tau)q + \tau \ge 2\sqrt{(1-\tau)\tau q}$ and $\sqrt{q(\|\bv\|_2^2 - q)} \le \sqrt{q}\|\bv\|_2$, so
\[
\|G\|_F \le \frac{2(1-\tau)\sqrt{q}\|\bv\|_2}{2\sqrt{(1-\tau)\tau q}} = \sqrt{\frac{1-\tau}{\tau}}\|\bv\|_2 \le \sqrt{\frac{1-\alpha_{\min}}{\alpha_{\min}}}\|\bv\|_2.
\]
This proves~\eqref{eq:score_bound}. For $p_i\in[\delta,1-\delta]$, $z_i^2\le\max\{(1-p_i)/p_i,p_i/(1-p_i)\}\le L=(1-\delta)/\delta$, so $\|\bv\|_2^2\le 1+kL+\binom{k}{2}L^2$. This makes the bound uniform over all tokens and references satisfying the hypothesis. \qed

\paragraph{Scale and zero-tail limit.}
For a perturbation $H$, the differential of normalization is $D V(U)[H]=(H-\langle H,V\rangle_F V)/\|U\|_F$. As $G$ is tangent, $\nabla_U\ln p_\theta=G/\|U\|_F$. Setting $\tau=0$ for $q>0$ in the exact norm gives $\|G\|_F=2\sqrt{\|\bv\|_2^2/q-1}$, which diverges as $q^{-1/2}$ when $q\downarrow0$ at fixed $\bv$. At $q=0$ the pure squared model assigns zero mass.

\paragraph{Embedding the independent baseline.}
If $u_{m,S}=0$ for $S\ne\emptyset$ and the constant vector is nonzero, $\|\psi_\theta(\bb\mid\bh)\|_2^2=\sum_m u_{m,\emptyset}^2=Z>0$. Equation~\eqref{eq:density} gives $p_\theta=\mu_{\bh}$ for every tail weight. For a shared family of reference maps that can be paired with this constant head, the unregularized population risk satisfies $\inf_\theta\E[-\log p_\theta(\bb\mid\bh)]\le\inf_\mu\E[-\log\mu_{\bh}(\bb)]$ by set inclusion.

\paragraph{Local KL geometry of positive square roots.}
The following identity concerns the positive root of a probability density~\citep{freeman1950transformations,tsuchida2025squared}. For fixed full-support laws $p,\mu$, put $a=\sqrt{p/\mu}$ and $a+\Delta=\sqrt{q/\mu}$ for a nearby probability law $q$. Write $\|\cdot\|_\mu$ for the $L^2(\mu)$ norm. Both roots have unit norm, so $-2\langle a,\Delta\rangle_\mu=\|\Delta\|_\mu^2$. As $\|\Delta\|_\mu\to0$ on the finite cube, $\max_{\bb}|\Delta(\bb)/a(\bb)|\to0$. Taylor expansion of $\ln(1+\Delta/a)$ therefore gives, in nats,
\[
\KL(p \| q) = -2\E_\mu\!\left[a^2\ln\!\left(1 + \frac{\Delta}{a}\right)\right] = -2\langle a, \Delta\rangle_\mu + \|\Delta\|_\mu^2 + o(\|\Delta\|_\mu^2) = 2\|\Delta\|_{L^2(\mu)}^2 + o(\|\Delta\|_{L^2(\mu)}^2).
\]

\subsection{Proof of Theorem~\ref{thm:cfg_invariance} and Properties of Bitwise Guidance}
\label{app:guidance}

\paragraph{Invariance and recovery.}
Fix a prefix and a branch $s\in\{c,u\}$. For $Q_s\in\OM=\{Q\in\R^{M\times M}:Q^\top Q=I_M\}$, replacing $U_s$ by $Q_sU_s$ preserves $Z_s=\|U_s\|_F^2$. It also preserves $S_t^{(s)}(b)$ because $\|Q_s\psi_s\|_2^2=\|\psi_s\|_2^2$ for every suffix, hence also after taking the reference expectation. Thus each branch preserves $W_t^{(s)}(b)$ and $\ell_t^{(s)}$ separately. For fixed $\bb$, let $r_t$ be evaluated along $\bb_{<t}$. Then each guided conditional, and hence the joint law
\[
 q_{w,T}(\bb)=\prod_{t=1}^k r_t^{b_t}(1-r_t)^{1-b_t},
\]
is invariant under $\OM\times\OM$. Each factor sums to one over the current bit, so iterating the sums from $k$ down to $1$ normalizes the joint law. At $T=1$, $w=1$ gives $r_t=\sigma(\ell_t^{(c)})=p_c(b_t=1\mid\bb_{<t})$ by Theorem~\ref{thm:parseval}. The chain rule recovers $p_c$. At $w=0$ it similarly recovers $p_u$. \qed

\paragraph{Why linear amplitude extrapolation can fail.}
Linear Sphere combines normalized matrices $\hat U_s=U_s/\|U_s\|_F$ as $\widetilde U=(1-w)\hat U_u+w\hat U_c$ before normalizing the result. In the implementation, the reference logits use the same extrapolation followed by the soft clamp and the tail weight is $\tau_c$.
Take $k = M = 1$, uniform $\mu_0$, $\hat\psi_u(s_1) = 1$, $\hat\psi_c(s_1) = s_1 \in \{-1,+1\}$, a common tail weight $\tau\in[\alpha_{\min},1)$, $w>1$ and $T=1$. Linear amplitude extrapolation gives $\tilde\psi_+(s_1) = (1-w) + w s_1$ with $Z_+ = (1-w)^2 + w^2$ and $\tilde\psi_+(+1)^2 = 1$. Flipping the gauge sign $\hat\psi_c \mapsto -\hat\psi_c$ leaves $p_c$ unchanged, yet produces $\tilde\psi_-(s_1) = (1-w) - w s_1$ with identical $Z_- = (1-w)^2 + w^2$ and $\tilde\psi_-(+1)^2 = (1-2w)^2$. The change in $P(b_1=1)$ is
\[
\frac{1}{2}(1-\tau)\frac{(1-2w)^2 - 1}{(w-1)^2 + w^2} = (1-\tau)\frac{2w(w-1)}{(w-1)^2 + w^2}.
\]

For $w=2$ and $\tau=0.05$ the change is $0.76$. Both branches are uniform, so~\eqref{eq:dual_cfg} gives $1/2$ for either sign.

\paragraph{Monotonicity at a prefix and decay of suppressed tokens.}
At a fixed prefix, differentiating~\eqref{eq:dual_cfg} gives $\partial_w r_t=r_t(1-r_t)(\ell_t^{(c)}-\ell_t^{(u)})/T$. Its sign is fixed for $T>0$. For a fixed token $\bb$ and $T=1$, define $\eta_t(w)=\ell_t^{(u)}+w(\ell_t^{(c)}-\ell_t^{(u)})$, evaluated along its prefixes. With $r_t=\sigma(\eta_t(w))$,
\[
f(w)=\log q_{w,1}(\bb)=
\sum_{t=1}^k \left[b_t\log r_t+(1-b_t)\log(1-r_t)\right]
=\sum_{t=1}^k\left[b_t\eta_t(w)-\log(1+e^{\eta_t(w)})\right].
\]
Each $\eta_t$ is affine, so $f''(w)=-\sum_t r_t(1-r_t)(\ell_t^{(c)}-\ell_t^{(u)})^2\le 0$. If $p_c(\bb)<p_u(\bb)$, concavity and recovery imply $f'(w)\le f(1)-f(0)=\log p_c(\bb)-\log p_u(\bb)<0$ for $w\ge 1$. Thus $q_{w,1}(\bb)$ strictly decreases on this interval.

\paragraph{Bit order and global reweighting.}
Take $k=2$, $p_u$ uniform and $p_c(00,01,10,11)=(0.45,0.05,0.25,0.25)$ at $w=2$, $T=1$. Both laws belong to~\eqref{eq:density}. For either $p$, choose $\mu_0=1/4$, $\tau=0.05$ and $\psi(\bb)=\sqrt{(4p(\bb)-\tau)/(1-\tau)}$. This has $Z=1$ and the two-bit Walsh basis is complete at degree two.

Sampling $b_1$ first gives $P_{1\to 2}(b_1=0)=1/2$, since both branches give that marginal. Global reweighting by $p_c^2/p_u$ gives $P_{\mathrm{glob}}(b_1=0)=(0.45^2+0.05^2)/(0.45^2+0.05^2+2\cdot0.25^2)=0.205/0.330$. In reverse order, the conditional branch has $p_c(b_2=0)=7/10$ and $p_c(b_1=0\mid b_2)=9/14$ or $1/6$ for $b_2=0$ or $1$. The unconditional branch is uniform, so guidance squares each odds ratio. In particular, a conditional probability $p$ becomes $p^2/(p^2+(1-p)^2)$. Marginalizing $b_2$ gives
\[
 P_{2\to1}(b_1=0)=\frac{49}{58}\frac{81}{106}+\frac{9}{58}\frac{1}{26}\simeq0.6515.
\]
Thus the two bit orders give different probabilities to the same event, and neither equals the globally reweighted probability.

\clearpage
% ============================================================================
\section{Fused Dual-Parseval Triton Kernel Pseudocode}
\label{app:algorithm}

Algorithm~\ref{alg:triton} follows \texttt{\_walsh\_deg2\_dual\_cfg\_kernel} in \texttt{src/triton\_walsh.py}. Each GPU program samples one token. All indices start at zero and slices exclude the right endpoint. Packed columns store the constant, the $k$ linear terms, then pairs in upper-triangular row order. The two branches share the bit prefix.

\begin{algorithm}[H]
\caption{Fused Dual-Parseval bitwise guidance for one token}
\label{alg:triton}
\begin{algorithmic}[1]
\REQUIRE For each branch $s\in\{c,u\}$, logits $\ell_s\in\R^k$, coefficients $U_s\in\R^{M\times D}$ and tail weight $\tau_s$. Independent uniform draws $r\in[0,1)^k$, guidance weight $w$ and temperature $T>0$.
\ENSURE Coupled binary token $\bb \in \{0, 1\}^k$.
\STATE For both branches, $p_s\leftarrow\operatorname{clip}(\sigma(\ell_s),10^{-6},1-10^{-6})$, $z_s^{(1)}\leftarrow\sqrt{(1-p_s)/p_s}$ and $z_s^{(0)}\leftarrow-\sqrt{p_s/(1-p_s)}$.
\STATE Load $c_s\leftarrow U_s[:,0]$ and $a_s\leftarrow U_s[:,1:k+1]$ for both branches.
\STATE \textbf{Precompute the row energies for both branches.}
\FOR{$i = 0$ to $k-1$}
\STATE For each branch $s$ and channel $m$, load $u_{s,m,i,(i+1):k}$ and set $R_{s,m,i}\leftarrow\sum_{j=i+1}^{k-1}u_{s,m,i,j}^2$.
\ENDFOR
\STATE For each branch, $Z_s\leftarrow\max\!\big(\sum_{m=0}^{M-1}[c_{s,m}^2+\sum_{i=0}^{k-1}(a_{s,m,i}^2+R_{s,m,i})],10^{-12}\big)$.
\STATE \textbf{Draw the bits in order.}
\FOR{$t = 0$ to $k-1$}
\FOR{$s\in\{c,u\}$}
\STATE Load $u_{s,:,t,(t+1):k}$ and compute $Q_{s,m}\leftarrow\sum_{i=t+1}^{k-1} R_{s,m,i}$ for each channel.
\FOR{$b\in\{0,1\}$}
\STATE $c_s^{(b)}\leftarrow c_s+a_{s,:,t}\,z_{s,t}^{(b)}$ and $a_{s,:,j}^{(b)}\leftarrow a_{s,:,j}+u_{s,:,t,j}\,z_{s,t}^{(b)}$ for $j>t$.
\STATE $S_t^{(s)}(b)\leftarrow \sum_{m=0}^{M-1}[(c_{s,m}^{(b)})^2+\sum_{j=t+1}^{k-1}(a_{s,m,j}^{(b)})^2+Q_{s,m}]$.
  \ENDFOR
\STATE $W_1^{(s)}\leftarrow\max\!\big(p_{s,t}[(1-\tau_s)S_t^{(s)}(1)+\tau_s Z_s],10^{-30}\big)$.
\STATE $W_0^{(s)}\leftarrow\max\!\big((1-p_{s,t})[(1-\tau_s)S_t^{(s)}(0)+\tau_s Z_s],10^{-30}\big)$.
\STATE $\ell_t^{(s)}\leftarrow\log W_1^{(s)}-\log W_0^{(s)}$.
\ENDFOR
\STATE $\mathrm{prob}_t\leftarrow\sigma\!\big((\ell_t^{(u)}+w(\ell_t^{(c)}-\ell_t^{(u)}))/T\big)$ and $b_t\leftarrow\mathbf{1}[r_t<\mathrm{prob}_t]$.
\STATE For both branches, update $c_s\leftarrow c_s+a_{s,:,t}\,z_{s,t}^{(b_t)}$ and $a_{s,:,j}\leftarrow a_{s,:,j}+u_{s,:,t,j}\,z_{s,t}^{(b_t)}$ for $j>t$.
\ENDFOR
\STATE \textbf{return} $\bb = (b_0,\dots,b_{k-1})$.
\end{algorithmic}
\end{algorithm}

\paragraph{Enumeration protocol.}
For every $k\in\{2,4,8\}$, $w\in\{0,1,5\}$ and $T\in\{1,0.85\}$ we enumerate all $2^k$ states. Walsh uses $M\in\{1,4,8\}$, distinct nonuniform references and seven pairs $(\tau_c,\tau_u)$. Five pairs use equal weights from $\{0,10^{-3},0.05,0.5,0.999\}$. The remaining pairs are $(0.001,0.5)$ and $(0.35,0.02)$. The mixture tests use $R\in\{4,16,64\}$ and tail floors in $\{0,10^{-3},0.5\}$.

\paragraph{Numerical checks.}
Across the 378 Walsh cases, the maximum next-bit error is $1.32\times10^{-14}$ in FP64 and $4.09\times10^{-6}$ in Triton FP32. For $T=1$ and $w\in\{0,1\}$ the maximum absolute error in the recovered joint mass is $9.31\times10^{-8}$ in Triton FP32. On the two-bit example in Section~\ref{sec:parseval}, the kernel recovers the conditional and joint probabilities to within $3\times10^{-8}$. Across 162 mixture cases, the largest FP32 next-bit error is $9.67\times10^{-7}$ and permuting components changes probabilities by at most $1.20\times10^{-6}$.

Under independent branch rotations at $k=32$, the largest FP32 step changes are $1.61\times10^{-6}$ for four channels and $1.85\times10^{-6}$ for eight. With $200{,}000$ Triton draws at $k=10$, total variation from the exact law is $0.01775$, close to the Monte Carlo expectation of $0.01709$.

\clearpage
% ============================================================================
\section{Extended Frozen-Backbone Diagnostics and Ablations}
\label{app:gate4_extra}

\paragraph{Likelihood across distillation epochs.}
The four-channel head has lower NLL than ResMoB-64 at all six shared epochs on real conditional, real unconditional and synthetic conditional tokens (Table~\ref{tab:app_paired_traj}). Even its highest logged conditional NLL on real data is below the mixture's best on each backbone. Table~\ref{tab:app_distill_replay} reports checkpoint selection and the separate B head-width control. Synthetic and real validation select the same checkpoint in 13 of 14 runs.

The replacement heads need no further neural calls after predicting their parameters. Both mixture samplers use the same weights for parameter (\texttt{logit\_extrap}) and posterior (\texttt{posterior\_logratio}) guidance.

\begin{table}[ht]
\centering
\caption{\textbf{Paired distillation trajectories.} Alongside absolute conditional NLL, we report $L_{\mathrm{MoB}}-L_{\mathrm{M4}}$ in bits/token at the same epoch. Positive values favor Walsh. B and H use clean prefixes ($p=0$).}
\label{tab:app_paired_traj}
\vskip 0.05in
\footnotesize
\setlength{\tabcolsep}{4pt}
\begin{tabular}{@{}rrrrrrrrrrr@{}}
\toprule
Epoch & \multicolumn{2}{c}{Real Cond $\Delta$} & \multicolumn{2}{c}{Synth Val $\Delta$} & \multicolumn{2}{c}{Real Uncond $\Delta$} & \multicolumn{2}{c}{B Real Cond NLL} & \multicolumn{2}{c}{H Real Cond NLL} \\
\cmidrule(lr){2-3}\cmidrule(lr){4-5}\cmidrule(lr){6-7}\cmidrule(lr){8-9}\cmidrule(lr){10-11}
& B & H & B & H & B & H & M4 & MoB & M4 & MoB \\
\midrule
1 & +0.1324 & +0.1373 & +0.1177 & +0.1389 & +0.1284 & +0.1452 & 26.8335 & 26.9659 & 26.8742 & 27.0115 \\
2 & +0.1284 & +0.1399 & +0.1153 & +0.1397 & +0.1242 & +0.1457 & 26.7730 & 26.9014 & 26.8181 & 26.9580 \\
4 & +0.1301 & +0.1481 & +0.1156 & +0.1440 & +0.1253 & +0.1514 & 26.7447 & 26.8748 & 26.8062 & 26.9543 \\
6 & +0.1376 & +0.1643 & +0.1213 & +0.1580 & +0.1327 & +0.1659 & 26.7391 & 26.8767 & 26.8197 & 26.9840 \\
8 & +0.1458 & +0.1817 & +0.1275 & +0.1729 & +0.1405 & +0.1814 & 26.7394 & 26.8852 & 26.8351 & 27.0168 \\
10 & +0.1495 & +0.1921 & +0.1299 & +0.1815 & +0.1441 & +0.1905 & 26.7417 & 26.8912 & 26.8448 & 27.0369 \\
\bottomrule
\end{tabular}
\end{table}

\begin{table}[ht]
\centering
\caption{\textbf{Checkpoint selection on real and synthetic validation sets.} The first eight rows are the distilled heads in Table~\ref{tab:frozen_adm50k}. In the last row, paired real NLLs correspond to the real-selected and synthetic-selected epochs, respectively.}
\label{tab:app_distill_replay}
\vskip 0.05in
\footnotesize
\setlength{\tabcolsep}{3.5pt}
\begin{tabular}{@{}llrrrrrc@{}}
\toprule
Backbone / Protocol & Head & Params & \shortstack{Real\\Best Ep.} & \shortstack{Synth\\Best Ep.} & \shortstack{Real Cond\\NLL} & \shortstack{Synth Val\\NLL} & Match \\
\midrule
BD-B ($p=0.0$) & IndBCE & 616,736 & 10 & 10 & 27.3165 & 27.9162 & Yes \\
BD-B ($p=0.0$) & ResMoB-64 & 2,833,761 & 4 & 4 & 26.8748 & 27.4790 & Yes \\
BD-B ($p=0.0$) & Walsh M4 & 2,836,837 & 6 & 6 & 26.7391 & 27.3616 & Yes \\
BD-B ($p=0.0$) & Walsh M8 & 4,464,537 & 6 & 6 & 26.7323 & 27.3533 & Yes \\
BD-H ($p=0.0$) & IndBCE & 1,347,104 & 4 & 4 & 27.3845 & 27.3345 & Yes \\
BD-H ($p=0.0$) & ResMoB-64 & 4,827,489 & 4 & 4 & 26.9543 & 26.9371 & Yes \\
BD-H ($p=0.0$) & Walsh M4 & 4,831,589 & 4 & 4 & 26.8062 & 26.7931 & Yes \\
BD-H ($p=0.0$) & Walsh M8 & 7,000,985 & 4 & 4 & 26.8022 & 26.7872 & Yes \\
\midrule
BD-B ($p=0.0$, $h=1536$) & Walsh M4 & 5,667,685 & 4 & 4 & 26.7152 & 27.3462 & Yes \\
BD-B ($p=0.1$) & IndBCE & 616,736 & 12 & 12 & 27.3997 & 27.9426 & Yes \\
BD-B ($p=0.1$) & ResMoB-64 & 2,833,761 & 8 & 8 & 26.9477 & 27.4941 & Yes \\
BD-B ($p=0.1$) & Walsh M4 & 2,836,837 & 12 & 12 & 26.8170 & 27.3804 & Yes \\
BD-B ($p=0.1$) & Walsh M8 & 4,464,537 & 12 & 12 & 26.8087 & 27.3703 & Yes \\
BD-H ($p=0.05$) & Walsh M4 & 4,831,589 & 4 & 6 & 26.7949 / 26.7966 & 26.8007 & No (+0.0017) \\
\bottomrule
\end{tabular}
\end{table}

\paragraph{Guidance and prefix perturbation.}
Table~\ref{tab:app_sym_gauge} compares guidance rules on a second seed. On B, clean prefixes give lower conditional NLL than perturbing prefixes with probability $0.1$. On H, a shorter run at $p=0.05$ gives slightly lower conditional NLL and slightly higher unconditional NLL.

\begin{table}[ht]
\centering
\caption{\textbf{Guidance on shared four-channel checkpoints.} Both rules use the same 5k search grid (seed $42$) and 5k evaluation protocol (seed $12345$).}
\label{tab:app_sym_gauge}
\vskip 0.05in
\footnotesize
\setlength{\tabcolsep}{4pt}
\begin{tabular}{@{}llrrrrrr@{}}
\toprule
Backbone & Eval Point (Seed 12345) & \multicolumn{2}{c}{Exact LogRatio} & \multicolumn{2}{c}{Linear Sphere} & $\Delta$ FID & $\Delta$ IS \\
\cmidrule(lr){3-4}\cmidrule(lr){5-6}
& & FID $\downarrow$ & IS $\uparrow$ & FID $\downarrow$ & IS $\uparrow$ & (exact $-$ sph) & (exact $-$ sph) \\
\midrule
\multirow{4}{*}{BitDance-B}
& Own winner (L4.0 vs.\ L4.8) & \textbf{8.497} & 178.19 & 8.634 & 180.44 & \textbf{$-$0.137} & $-$2.25 \\
& Matched L4.0 / 0.90 & \textbf{8.497} & 178.19 & 8.771 & 171.53 & \textbf{$-$0.274} & +6.66 \\
& Matched L4.8 / 0.90 & 8.670 & 188.22 & \textbf{8.634} & 180.44 & +0.036 & +7.78 \\
& Matched C2.5 / 0.90 & 10.670 & 217.86 & \textbf{10.249} & 215.08 & +0.421 & +2.78 \\
\midrule
\multirow{4}{*}{BitDance-H}
& Own winner (L6.5 vs.\ C2.8) & \textbf{8.191} & 175.77 & 8.654 & 183.14 & \textbf{$-$0.463} & $-$7.37 \\
& Matched L6.5 / 0.90 & \textbf{8.191} & 175.77 & 9.666 & 160.56 & \textbf{$-$1.475} & +15.21 \\
& Matched C2.8 / 0.95 & \textbf{8.235} & 201.99 & 8.654 & 183.14 & \textbf{$-$0.419} & +18.85 \\
& Matched C2.5 / 0.95 & \textbf{8.296} & 191.99 & 8.738 & 177.94 & \textbf{$-$0.442} & +14.05 \\
\bottomrule
\end{tabular}
\end{table}

\paragraph{Class conditioning on training and validation images.}
We match both splits across 100 distinct ImageNet-1k class IDs (Table~\ref{tab:app_diag_1k}). On H, the true label lowers NLL relative to the unconditional branch on training images but raises it on validation images, primarily at positions 32--255. It still outperforms a random label. The original diffusion loss shows the same reversal in label preference. On B, both losses favor the true label on both splits.

\begin{table}[ht]
\centering
\caption{\textbf{Class-matched diagnostics.} Each split uses ten images per class. Both losses use the same images.}
\label{tab:app_diag_1k}
\vskip 0.05in
\footnotesize
\setlength{\tabcolsep}{3pt}
\begin{tabular}{@{}llrrrrrrrr@{}}
\toprule
Model & Split & \multicolumn{4}{c}{Walsh $M{=}4$ Exact NLL (bits/tok)} & \shortstack{Pos.\ 0--31 / 32--255\\$\Delta_{\mathrm{t-u}}$} & \multicolumn{3}{c}{Official DiffLoss} \\
\cmidrule(lr){3-6}\cmidrule(lr){8-10}
& ($N{=}1$k) & True $y$ & Uncond. & Rand.\ $y$ & $\Delta_{\mathrm{t-u}}$ ($\pm$ SE) & & True $y$ & Uncond. & $\Delta_{\mathrm{t-u}}$ \\
\midrule
BD-B & Train & 26.2552 & 26.6253 & 27.1355 & $-$0.3701{\scriptsize$\pm$0.0076} & $-$0.233 / $-$0.390 & 0.97088 & 0.98717 & $-$0.01628 \\
BD-B & Val & 26.6495 & 26.7526 & 27.2457 & $-$0.1031{\scriptsize$\pm$0.0075} & $-$0.145 / $-$0.097 & 0.98847 & 0.99319 & $-$0.00471 \\
\midrule
BD-H & Train & 25.1926 & 25.9167 & 27.2361 & $-$0.7241{\scriptsize$\pm$0.0148} & $-$0.317 / $-$0.782 & 0.91757 & 0.94909 & $-$0.03152 \\
BD-H & Val & 26.7135 & 26.2353 & 27.4063 & \textbf{+0.4782}{\scriptsize$\pm$0.0134} & $-$0.042 / \textbf{+0.553} & 0.98501 & 0.96408 & \textbf{+0.02093} \\
\bottomrule
\end{tabular}
\end{table}

\begin{figure}[!ht]
\centering
\includegraphics[width=0.94\textwidth]{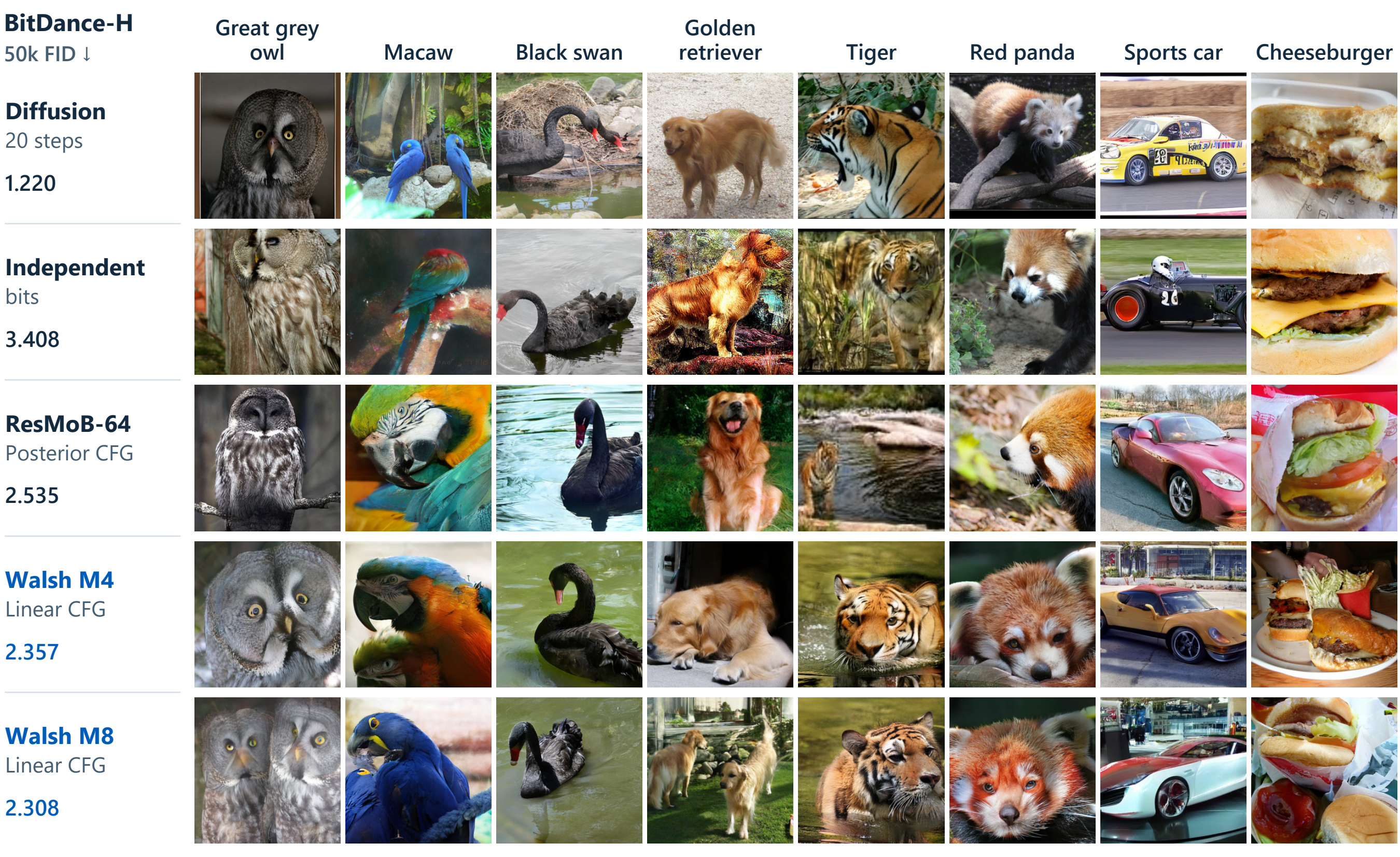}
\caption{\textbf{Class-aligned samples from frozen BitDance-H.} We follow the preview and 50k protocols of Figure~\ref{fig:visual_b1x}. Both Walsh heads use linear guidance.}
\label{fig:visual_h1x}
\end{figure}

\clearpage
% ============================================================================
\section{Reproducibility, Architectures, and Training Hyperparameters}
\label{app:repro}

Table~\ref{tab:app_repro} summarizes training. The controlled diffusion head predicts $x_1$ by squared error at $t\sim U[0,0.95]$. BAR-4 and BAR-8 share a checkpoint. Table~\ref{tab:app_dit_latency} reports timings at the selected settings.

\paragraph{Guidance schedules and timing.}
For linear guidance, masked generation uses $w_s=1+(w-1)s/(S-1)$ at steps $s=0,\ldots,S-1$. Frozen BitDance uses $w_i=1+(w-1)i/256$ at token positions $i=0,\ldots,255$. Constant guidance uses $w$ throughout. We time the same cached backbone and VAE in BF16 autocast with the original diffusion sampler or the replacement head. At batch size 64, decoding runs in two groups of 32 within the timing window.

\begin{table}[ht]
\centering
\caption{\textbf{Training and evaluation protocols.} On Imagenette we train the encoder and head on disjoint images using the same seed-42 training partition for the probe and recovery experiments.}
\label{tab:app_repro}
\vskip 0.05in
\footnotesize
\setlength{\tabcolsep}{3.5pt}
\begin{tabular}{@{} >{\raggedright\arraybackslash}p{2.0cm} >{\raggedright\arraybackslash}p{4.6cm} >{\raggedright\arraybackslash}p{4.7cm} >{\raggedright\arraybackslash}p{4.7cm} @{}}
\toprule
Component & Frozen Context Suites & Joint Masked DiT-M & Frozen Official BitDance-B/H \\
\midrule
Datasets & Imagenette ($7{,}575$ enc / $1{,}894$ head train; $2{,}048$ val) and CIFAR-10 ($40$k backbone / $10$k head train) & ImageNet-100 ($126{,}689$ train / $5{,}000$ val, $256\times 256$) & ImageNet-1k (1,000 classes); $58$k synth train, $2$k synth val, $5$k real IN-100 val \\
Tokenizers & BitDance \texttt{ae\_d16c32} ($k=32$), QLIP-28 ($k=28$), CIFAR BSQ ($k=16, 32$) & BitDance \texttt{ae\_d16c32} ($k=32$), QLIP-28 ($k=28$), $16\times 16$ grid & Official \texttt{ae\_d16c32.pt} ($k=32$, $16\times 16$ causal AR grid) \\
Backbone & Frozen coarse CNN ($d=256$); CIFAR AR 6-layer, 6-head, $d=384$ & Joint 12-layer DiT-M ($d=512$, 8 heads, $57.64$M params) & Frozen official \texttt{BitDance\_B\_1x} ($220.27$M, $d=768$) \& \texttt{H\_1x} ($897.67$M, $d=1280$) \\
Head Arch. & IndBCE linear ($d_h{=}0$); others MLP ($d_h{=}256$, drop $0.10$--$0.20$), $\alpha_{\min}{=}10^{-3}$; BAR 3-L TF ($d{=}192$); Diff 4-blk ResMLP ($d{=}384$) & IndBCE linear ($d_h{=}0$); Walsh/MoB MLP ($d_h{=}512$, drop $0.10$); BAR 3-L TF ($d{=}192$, 6H); Diff 4-blk AdaLN ResMLP ($d{=}512$) & All heads incl.\ IndBCE use MLP ($d_h{=}768$ for B, $1024$ for H; B width ctrl.\ $1536$), drop $0.05$ on Walsh/MoB, $\alpha_{\min}{=}10^{-3}$ \\
Optimization & AdamW (nats), lr $2\times 10^{-3}$ (Ind $3\times 10^{-3}$, wd $10^{-3}$), wd $0.01$, 20 ep coarse / 18 ep CIFAR \& abl.\ (fin.-samp.\ 28/22/18/18; BAR 30/25; Diff 40/35), clip $2.0$ & AdamW ($\beta_2{=}0.95$, nats), lr $3\times 10^{-4}\to 10^{-5}$ (5-ep warmup), wd $0.05$, eff.\ batch $256$ ($128{\times}2$ or $64{\times}4$), EMA $0.9995$, clip $1.0$, 100/80 ep & AdamW ($\beta_2{=}0.95$, nats), lr $10^{-3}\to 2\times 10^{-5}$ (0.5-ep warmup), wd $10^{-4}$, batch $64$ ($906$ steps/ep), EMA $0.999$, clip $1.0$, 6--12 ep \\
Regularization & Recovery and CIFAR generation use $\lambda_{L_1}=0.002$, ungated. Reconstruction uses $0.005$, gated $M{=}8$. & $\lambda_{\mathrm{L1}}{=}5\times 10^{-3}$ ($M{=}4,8$), class drop $0.10$, cosine mask $[0.15, 1]$ + $6\%$ full, Diff loss mult.\ $4$ & $\lambda_{\mathrm{L1}}{=}5\times 10^{-4}$ ($M{=}4$) / $3\times 10^{-4}$ ($M{=}8$ gated), class drop $0.10$, prefix $p=0$ (also $0.1$ or $0.05$) \\
Evaluation & $100$k Imagenette tokens for recovery. CIFAR selection uses $120$k test-pool tokens. & 5k FID/vsGT (torchvision Inc-v3), stratified 10-split IS, 2-layer MLP TokC2ST & 50k ADM-compatible FID/IS (\texttt{VIRTUAL\_\allowbreak imagenet256\_\allowbreak labeled.npz}), single-window GPU timing \\
\bottomrule
\end{tabular}
\end{table}

\begin{table}[ht]
\centering
\caption{\textbf{DiT-M on BitDance-32.} Median ms/image including 32 outer steps and decoding on an RTX~4090. The compiled posterior row uses the eager sampler's 5k FID. A dagger denotes random-order masked BCE.}
\label{tab:app_dit_latency}
\vskip 0.05in
\footnotesize
\setlength{\tabcolsep}{2.5pt}
\begin{tabular*}{\textwidth}{@{\extracolsep{\fill}}lrrrrr@{}}
\toprule
Head & Params & Batch 1 (ms) & Batch 16 (ms) & 5k FID $\downarrow$ & 50\% mask loss $\downarrow$ \\
\midrule
IndBCE & 16K & 98.18 & 34.20 & 30.765 & 28.0525 \\
BAR-4 (100 ep) & 1.73M & 288.96 & 42.56 & 31.116 & 27.8520$^\dagger$ \\
BAR-8 (100 ep) & 1.73M & 456.89 & 52.35 & 30.913 & 27.8520$^\dagger$ \\
Diffusion-20 (controlled) & 8.47M & 556.12 & 52.79 & 28.121 & (MSE 0.416) \\
ResMoB-64 (Parameter CFG) & 1.63M & 119.09 & 34.51 & 27.685 & 27.6037 \\
ResMoB-64 (Posterior CFG, eager) & 1.63M & 424.69 & 46.01 & 27.356 & 27.6037 \\
ResMoB-64 (Posterior CFG, compiled) & 1.63M & 115.26 & 36.95 & 27.356 & 27.6037 \\
\textbf{WalshDeg2 $M=4$} & 1.63M & 115.81 & 34.53 & \textbf{27.272} & 27.5380 \\
\textbf{WalshDeg2 $M=8$} & 2.72M & 120.56 & 34.61 & 27.330 & \textbf{27.5190} \\
\bottomrule
\end{tabular*}
\end{table}

\clearpage
% ============================================================================
\section{Complete Frozen-Context Ablations and CIFAR-10 BSQ Benchmarks}
\label{app:ablations}

Tables~\ref{tab:app_struct}, \ref{tab:app_reg} and~\ref{tab:app_finite} compare head structure, regularization and training set size with a frozen context and a single seed. The independent NLL anchors for the first two tables are $22.7183$ bits on BitDance-32 Coarse-64, $21.6406$ on QLIP-28 Coarse-32 and $12.0162$ and $23.6469$ on the 16- and 32-bit CIFAR-10 autoregressive tasks.

\begin{table}[ht]
\centering
\caption{\textbf{Structure ablations with frozen contexts.} Entries give the validation NLL reduction from IndBCE in bits/token (higher is better) and the peak gradient norm before clipping at $2.0$.}
\label{tab:app_struct}
\vskip 0.05in
\footnotesize
\setlength{\tabcolsep}{4pt}
\begin{tabular}{@{}lrrrrrrrr@{}}
\toprule
Variant & \multicolumn{2}{c}{BD32 c64 ($k=32$)} & \multicolumn{2}{c}{QLIP28 c32 ($k=28$)} & \multicolumn{2}{c}{CIFAR-16 AR} & \multicolumn{2}{c}{CIFAR-32 AR} \\
\cmidrule(lr){2-3}\cmidrule(lr){4-5}\cmidrule(lr){6-7}\cmidrule(lr){8-9}
& Gain $\uparrow$ & Max $\|\nabla\|$ & Gain $\uparrow$ & Max $\|\nabla\|$ & Gain $\uparrow$ & Max $\|\nabla\|$ & Gain $\uparrow$ & Max $\|\nabla\|$ \\
\midrule
Static $\mu$, $M{=}4$, $\tau{=}0$ & $-$3.9167 & 13.61 & $-$1.8546 & 10.07 & $-$0.2729 & 21.49 & $-$2.5875 & 38.19 \\
Static $\mu$, $M{=}4$, $\tau{=}10^{-3}$ & $-$3.9160 & 13.59 & $-$1.8539 & 10.06 & $-$0.2732 & 21.47 & $-$2.5892 & 38.15 \\
Adapt.\ $\mu$, $M{=}1$, $\tau{=}0$ & 0.6461 & 360,644.5 & 0.7427 & 50,871.2 & 1.4958 & 4,343.8 & 3.3491 & 807.0 \\
Adapt.\ $\mu$, $M{=}1$, $\tau{=}10^{-3}$ & 0.7215 & 18.15 & 0.8074 & 17.25 & 1.4900 & 18.82 & 3.3442 & 38.31 \\
Adapt.\ $\mu$, $M{=}1$, lrn.\ $\tau$ & 0.7189 & 13.49 & 0.8063 & 10.13 & 1.4838 & 17.94 & 3.3424 & 38.16 \\
Adapt.\ $\mu$, $M{=}2$, lrn.\ $\tau$ & 0.7242 & 13.13 & 0.8415 & 10.11 & 1.5089 & 18.28 & 3.3442 & 37.59 \\
Adapt.\ $\mu$, $M{=}4$, $\tau{=}0$ & \textbf{0.7294} & 13.70 & 0.8803 & 10.42 & 1.5132 & 18.83 & 3.3456 & 37.01 \\
Adapt.\ $\mu$, $M{=}4$, $\tau{=}10^{-3}$ & 0.7268 & 13.68 & 0.8817 & 10.41 & 1.5122 & 18.81 & 3.3442 & 36.97 \\
Adapt.\ $\mu$, $M{=}4$, lrn.\ $\tau$ & 0.7214 & 12.73 & 0.8803 & 9.84 & 1.5109 & 17.72 & 3.3446 & 35.31 \\
Adapt.\ $\mu$, $M{=}8$, lrn.\ $\tau$ & 0.7229 & 12.43 & \textbf{0.8903} & 9.45 & 1.5133 & 17.30 & 3.3440 & 34.62 \\
\midrule
ResidualMoB-32 & 0.2594 & 4.31 & 0.8373 & 3.33 & 1.8700 & 1.88 & 5.2239 & 3.04 \\
ResidualMoB-64 & 0.2666 & 4.10 & 0.8787 & 3.19 & \textbf{1.9407} & 1.88 & \textbf{5.5973} & 2.73 \\
SharedBorn ($R{=}64, M{=}4$) & --- & --- & --- & --- & 1.9338 & 3.48 & 5.5354 & 9.42 \\
SharedBorn ($R{=}64, M{=}4$, pure) & --- & --- & --- & --- & 1.9375 & 5.86 & 5.5369 & 9.79 \\
\bottomrule
\end{tabular}
\end{table}

\begin{table}[ht]
\centering
\caption{\textbf{Regularization for four-channel WalshDeg2.} Entries report the NLL gain over IndBCE (bits/token) and the pairwise participation ratio $(\sum_j e_j)^2/(N_{\mathrm{pair}}\sum_j e_j^2)$ in parentheses.}
\label{tab:app_reg}
\vskip 0.05in
\footnotesize
\begin{tabular}{@{}lrrrr@{}}
\toprule
Regularizer ($M=4$) & BD32 c64 & QLIP28 c32 & CIFAR-16 AR & CIFAR-32 AR \\
\midrule
Unregularized & 0.7119 (0.570) & 0.8688 (0.765) & \textbf{1.5118} (0.690) & 3.3448 (0.581) \\
Order-weighted $L_2$ ($10^{-3}, 10^{-2}$) & 0.7137 (0.563) & 0.8706 (0.762) & 1.5117 (0.688) & 3.3449 (0.581) \\
Order-weighted $L_2$ ($5{\times}10^{-3}, 5{\times}10^{-2}$) & 0.7216 (0.552) & 0.8786 (0.757) & 1.5105 (0.681) & 3.3443 (0.581) \\
Order-weighted $L_2$ ($10^{-2}, 2{\times}10^{-1}$) & 0.7369 (0.553) & 0.8946 (0.734) & 1.5007 (0.663) & 3.3372 (0.584) \\
$L_1$ ($5\times 10^{-4}$) & 0.7166 (0.555) & 0.8707 (0.743) & 1.5115 (0.686) & 3.3449 (0.577) \\
$L_1$ ($2\times 10^{-3}$) & 0.7214 (0.532) & 0.8803 (0.737) & 1.5109 (0.676) & 3.3446 (0.565) \\
$L_1$ ($5\times 10^{-3}$) & 0.7383 (0.500) & 0.8933 (0.691) & 1.5088 (0.658) & 3.3435 (0.562) \\
$L_1$ ($1\times 10^{-2}$) & 0.7440 (0.468) & 0.9037 (0.611) & 1.5011 (0.620) & 3.3407 (0.541) \\
Gated $L_1$ ($2\times 10^{-3}$) & 0.7243 (0.516) & 0.8851 (0.725) & 1.5109 (0.669) & \textbf{3.3456} (0.566) \\
Gated $L_1$ ($5\times 10^{-3}$) & \textbf{0.7455} (0.481) & \textbf{0.9075} (0.677) & 1.5082 (0.653) & 3.3452 (0.561) \\
\bottomrule
\end{tabular}
\end{table}

\paragraph{Residual pairwise dependence on Imagenette.}
The probe and recovery experiments use the same training split and different subsamples of the same validation pool. In Table~\ref{tab:context_probe}, we clip $z_i=(b_i-p_i)/\sqrt{p_i(1-p_i)}$ to $[-10,10]$ and compute $E_2^{\mathrm{stat}}=\sum_{i<j}(\E[z_i z_j])^2$. The null baseline ranges from $0.0059$ to $0.0061$. We also regress $z_i z_j$ on $\bh$ with ridge regularization. The top $10\%$ of pairs account for $65.5\%$ of positive squared-correlation mass on Coarse-32 and $54.7\%$ on Coarse-64.
\clearpage
\begin{table}[!htbp]
\centering
\caption{\textbf{Training token budgets.} Validation NLL reduction in bits/token relative to IndBCE retrained at each fraction. Bold marks the best single-pass head. BitAR is the sequential reference.}
\label{tab:app_finite}
\vskip 0.05in
\footnotesize
\setlength{\tabcolsep}{3pt}
\begin{tabular}{@{}llrrrrrrrr@{}}
\toprule
Dataset & Frac. & IndBCE & GroupSM & ResMoB32 & ResMoB64 & \shortstack{Walsh\\Unreg} & \shortstack{Walsh\\L2} & \shortstack{Walsh\\L1} & \shortstack{BitAR\\(AR)} \\
\midrule
\multirow{4}{*}{BD32 c64}
& 10\% & 22.7803 & $-$0.847 & 0.011 & 0.007 & 0.303 & \textbf{0.309} & 0.306 & 0.276 \\
& 25\% & 22.7408 & $-$0.463 & 0.067 & 0.091 & 0.461 & 0.467 & \textbf{0.468} & 0.710 \\
& 50\% & 22.7273 & $-$0.192 & 0.151 & 0.162 & 0.577 & 0.589 & \textbf{0.590} & 0.901 \\
& 100\% & 22.7182 & $-$0.002 & 0.254 & 0.252 & 0.714 & 0.725 & \textbf{0.729} & 1.000 \\
\midrule
\multirow{4}{*}{QLIP28 c32}
& 10\% & 21.7233 & $-$0.373 & 0.327 & \textbf{0.338} & 0.315 & 0.324 & 0.330 & $-$0.075 \\
& 25\% & 21.6705 & $-$0.149 & 0.509 & \textbf{0.544} & 0.523 & 0.532 & 0.532 & 0.345 \\
& 50\% & 21.6514 & 0.034 & 0.673 & 0.707 & 0.701 & \textbf{0.712} & 0.710 & 0.629 \\
& 100\% & 21.6408 & 0.177 & 0.849 & \textbf{0.882} & 0.867 & 0.878 & 0.879 & 0.971 \\
\midrule
\multirow{4}{*}{CIFAR-16 AR}
& 10\% & 12.0730 & 0.951 & 1.722 & \textbf{1.784} & 1.402 & 1.401 & 1.402 & 1.523 \\
& 25\% & 12.0354 & 1.022 & 1.765 & \textbf{1.838} & 1.441 & 1.440 & 1.442 & 1.785 \\
& 50\% & 12.0219 & 1.064 & 1.813 & \textbf{1.881} & 1.470 & 1.471 & 1.470 & 1.939 \\
& 100\% & 12.0163 & 1.118 & 1.873 & \textbf{1.945} & 1.516 & 1.515 & 1.515 & 2.064 \\
\midrule
\multirow{4}{*}{CIFAR-32 AR}
& 10\% & 23.7653 & 2.123 & 4.828 & \textbf{5.164} & 3.178 & 3.178 & 3.179 & 5.863 \\
& 25\% & 23.6897 & 2.264 & 4.947 & \textbf{5.330} & 3.209 & 3.208 & 3.207 & 6.653 \\
& 50\% & 23.6603 & 2.370 & 5.063 & \textbf{5.461} & 3.261 & 3.261 & 3.261 & 7.017 \\
& 100\% & 23.6470 & 2.497 & 5.202 & \textbf{5.600} & 3.344 & 3.344 & 3.344 & 7.241 \\
\bottomrule
\end{tabular}
\end{table}

\begin{table}[!htbp]
\centering
\caption{\textbf{Dependence probe on 32-bit Imagenette tokens.} $\Delta_{\mathrm{corr}}$ is independent NLL minus the mean for two autoregressive orders. The probe uses up to 80k validation tokens, compared with 100k for recovery (Table~\ref{tab:recovery}).}
\label{tab:context_probe}
\vskip 0.05in
\small
\begin{tabular*}{0.94\textwidth}{@{\extracolsep{\fill}}lrrrrr@{}}
\toprule
Context & No context & 50\% masked & Causal & Coarse-32 & Coarse-64 \\
\midrule
$\Delta_{\mathrm{corr}}$ (bits/token) & 0.400 & 0.256 & 0.145 & 0.788 & 0.929 \\
$E_2^{\mathrm{stat}}$ & 0.5473 & 0.3612 & 0.2204 & 0.7442 & 0.8627 \\
\bottomrule
\end{tabular*}
\end{table}

\begin{table}[!htbp]
\centering
\caption{\textbf{Imagenette reconstruction without CFG.} Best FID over temperatures $\{1,0.85,0.70,0.55,0.40,0.25\}$ or diffusion noise scales $\{1,0.9,0.8,0.65,0.5,0.35,0\}$ on $2{,}048$ images. Walsh uses $\lambda_{L_1}=0.005$ with gates for $M=8$.}
\label{tab:reconstruction}
\vskip 0.05in
\footnotesize
\setlength{\tabcolsep}{2.5pt}
\begin{tabular*}{\textwidth}{@{\extracolsep{\fill}}lrrrrrrrrr@{}}
\toprule
Context & IndBCE & ResMoB-32 & Diff-10 & Diff-20 & BAR-4 & BAR-8 & Walsh M4 & Gated M8 & BitAR \\
\midrule
Coarse-32 & 149.06 & 149.04 & 149.33 & 149.07 & 143.69 & 140.69 & 139.71 & 136.73 & 134.22 \\
Coarse-64 & 76.58 & 72.18 & 73.01 & 73.51 & 69.48 & 65.50 & 67.57 & 68.42 & 63.77 \\
\bottomrule
\end{tabular*}
\end{table}

\paragraph{Reconstruction and generation.}
Table~\ref{tab:reconstruction} uses separately trained reconstruction heads. For CIFAR-10, we split 50k training images between the backbone and the heads. Checkpoint selection uses 120k tokens sampled from the standard test set, which also supplies the real images for FID. Table~\ref{tab:cifar_generation} reports the best setting per head within the same sweep.

\begin{table}[!htbp]
\centering
\caption{\textbf{CIFAR-10 generation with frozen autoregressive backbones.} Best FID on 5k images at each bit width over $T\in\{0.8,0.9,1\}$ or diffusion noise scale in $\{0,0.5,1\}$. Both Walsh heads are ungated.}
\label{tab:cifar_generation}
\vskip 0.04in
\footnotesize
\begin{tabular*}{0.94\textwidth}{@{\extracolsep{\fill}}lrr@{\hspace{2.8em}}lrr@{}}
\toprule
Head & 16 bits & 32 bits & Head & 16 bits & 32 bits \\
\cmidrule(r){1-3}\cmidrule(l){4-6}
IndBCE & 122.10 & 136.69 & SharedBorn & 63.53 & 65.98 \\
Group softmax & 79.56 & 109.96 & BitAR & 63.04 & 63.17 \\
ResMoB-32 & \textbf{61.84} & 63.51 & BAR-4 & 65.84 & 66.72 \\
ResMoB-64 & 63.49 & \textbf{62.00} & BAR-8 & 63.27 & 65.04 \\
Walsh $M=4$ & 65.06 & 92.69 & Diffusion-10 & 68.90 & 67.88 \\
Walsh $M=8$ & 63.24 & 92.79 & Diffusion-20 & 71.50 & 68.52 \\
RankR & 69.73 & 65.73 & GT reconstruction & 30.01 & 19.07 \\
\bottomrule
\end{tabular*}
\end{table}

\noindent\textit{Separate 16-bit sweep.} We retrained the heads on the same task and refined the sampling grid. Walsh $M=8$ reached $66.90$ FID at $T=0.70$. At their best noise scale of $0.85$, 10- and 20-step diffusion reached $68.19$ and $68.41$ FID, respectively.

\clearpage
\section{Additional Quantitative Comparisons}
\label{app:full_results}

\subsection{Likelihood across protocols and the finite-rank example}
\begin{figure}[htbp]
\centering
\includegraphics[width=\textwidth]{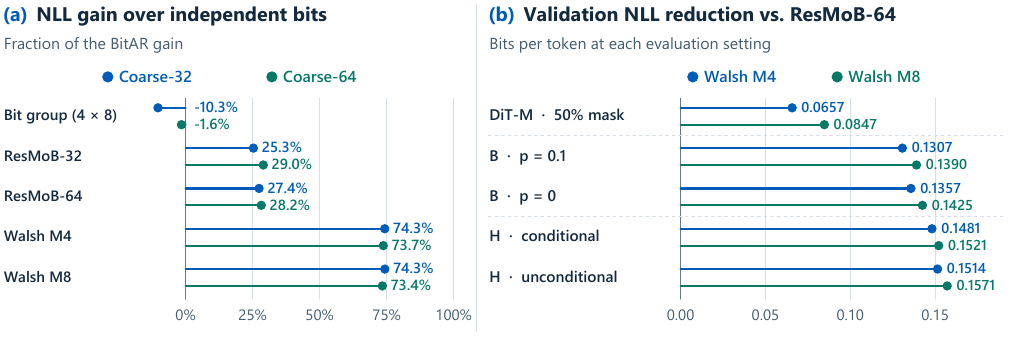}
\caption{\textbf{Likelihood gains by protocol.} (a) Recovery of the 32-step BitAR gain over independent bits on Imagenette. (b) ResMoB-64 NLL minus Walsh NLL in bits/token. DiT-M uses 50\% masking. For frozen BitDance-B and H, $p$ denotes the training prefix perturbation rate, with $p=0$ on H.}
\label{fig:nll_protocols}
\end{figure}

Figure~\ref{fig:nll_protocols} separates frozen contexts, partially masked DiT-M grids and teacher-forced autoregressive prefixes. The four-channel head improves on the mixture across the BitDance-32 protocols. Backbone size, training objective and available context vary together.

\begin{table}[htbp]
\centering
\caption{\textbf{Separation on 16 coupled pairs.} Fitted and analytic errors are $2^{32}\|p^\star-q\|_2^2$. The $\tau$ rows give tail weights and the gap is the rank-65 bound minus analytic error. Full Walsh fits use 400k uniform Monte Carlo draws. Other errors are exact.}
\label{tab:separation_full}
\vskip 0.06in
\small
\begin{tabular*}{0.95\textwidth}{@{\extracolsep{\fill}}lrrr@{}}
\toprule
Model / Bound & $\rho{=}0.05$ & $\rho{=}0.10$ & $\rho{=}0.20$ \\
\midrule
Analytic $\tau{=}(1{-}P\rho^2)/2$ & 0.4800 & 0.4200 & 0.1800 \\
Analytic Walsh ($E_{\ge 3}$) & 0.000009 & 0.000579 & 0.040981 \\
Rank-65 Eckart--Young bound & 0.000459 & 0.007779 & 0.156181 \\
Guaranteed gap ($72\rho^4$) & 0.000450 & 0.007200 & 0.115200 \\
\midrule
MLE Walsh M1 (pair, learned $\tau$) & 0.000354 & 0.001491 & 0.063565 \\
\quad (learned $\hat\tau$) & (0.596) & (0.400) & (0.181) \\
MLE Walsh M1 (pair, $\tau{=}10^{-3}$) & 0.000599 & 0.004615 & 0.102629 \\
MLE Walsh M1 (full, learned $\tau$) & 0.008617 & 0.012223 & 0.071262 \\
MLE Walsh M4 (full, learned $\tau$) & 0.020517 & 0.022215 & 0.079918 \\
MLE Walsh M4 (full, $\tau{=}10^{-3}$) & 0.028497 & 0.030119 & 0.088712 \\
\midrule
Bernoulli mixture $R=4$ & 0.037768 & 0.147190 & 0.761573 \\
Bernoulli mixture $R=8$ & 0.029416 & 0.111935 & 0.646991 \\
Bernoulli mixture $R=16$ & 0.013213 & 0.054675 & 0.528166 \\
Bernoulli mixture $R=64$ & 0.025807 & 0.051312 & 0.380195 \\
Bernoulli mixture $R=65$ & 0.025208 & 0.052902 & 0.382093 \\
\bottomrule
\end{tabular*}
\end{table}

We fit each model on 200k synthetic tokens. At $\rho=0.20$ the construction has analytic KL $0.0270$ bits. For fitted models, we estimate KL by subtracting the analytic target entropy from mean NLL on 100k test tokens, flooring at zero. The pair-restricted fit with learned tail gives $0.0200$ bits and mixtures with 64 and 65 components give $0.145$--$0.148$ bits.

For the gradient test in Figure~\ref{fig:verify}a we run 1,500 AdamW steps with learning rate $0.005$ and batch size 512. Only the two $L_1$-regularized runs clip updates at $2.0$. We report peak norms before clipping.

\clearpage
\subsection{Joint training and sampling controls}
\label{app:joint_controls}
Table~\ref{tab:joint_full} reports selected operating points on $256\times256$ ImageNet-100 under linear guidance. We tune on 2k generated images and evaluate on 5k (seed $2026$). FID uses real validation images, while vsGT uses their tokenizer reconstructions. The reconstruction FIDs are $5.396$ on BitDance-32 and $8.416$ on QLIP-28. Each of ten stratified IS splits contains five images per class~\citep{salimans2016is}. For TokC2ST~\citep{lopezpaz2017c2st} we draw 40k tokens per source (real and generated), splitting each equally for training and evaluation. An MLP ($k\to128\to128\to1$) predicts the source. Chance AUC is $0.5$.

At 50\% masking on BitDance-32, four-channel WalshDeg2 improves NLL over ResMoB-64 at all nine recorded epochs. At 85\% masking it leads at six, and the final margin narrows from $0.0657$ to $0.0024$ bits/token.

\begin{table}[htbp]
\centering
\caption{\textbf{ImageNet-100 sampling controls.} The two fixed FID columns use $T=1$ (unit noise scale for diffusion). The remaining generation metrics use the settings in Table~\ref{tab:joint_transfer} and 32 outer steps. BD-32 denotes BitDance-32. Parentheses after BAR give training epochs.}
\label{tab:joint_full}
\vskip 0.06in
\footnotesize
\setlength{\tabcolsep}{1.65pt}
\begin{tabular*}{\textwidth}{@{\extracolsep{\fill}}llrrrrrrrr@{}}
\toprule
Tokens & Head & Params & \shortstack{50\% mask\\loss $\downarrow$} & \shortstack{$w{=}1$\\FID $\downarrow$} & \shortstack{$w{=}4$\\FID $\downarrow$} & \shortstack{Tuned\\FID $\downarrow$} & \shortstack{vsGT\\FID $\downarrow$} & \shortstack{Stratified\\IS $\uparrow$} & \shortstack{TokC2ST\\AUC $\downarrow$} \\
\midrule
\multirow{10}{*}{BD-32} & IndBCE & 16K & 28.0525 & 137.12 & 66.77 & 30.765 & 28.845 & 57.63{\scriptsize$\pm$1.40} & 0.6356 \\
 & BAR-4 (60) & 1.73M & 28.0195$^\dagger$ & 119.09 & 58.92 & 36.002 & 32.593 & 45.64{\scriptsize$\pm$1.40} & 0.5600 \\
 & BAR-8 (60) & 1.73M & 28.0195$^\dagger$ & 112.09 & 52.96 & 35.171 & 32.098 & 48.33{\scriptsize$\pm$1.97} & 0.5683 \\
 & BAR-4 (100) & 1.73M & 27.8520$^\dagger$ & 114.56 & 51.61 & 31.116 & 28.497 & 53.67{\scriptsize$\pm$1.55} & 0.5596 \\
 & BAR-8 (100) & 1.73M & 27.8520$^\dagger$ & 107.40 & 46.85 & 30.913 & 28.155 & 50.83{\scriptsize$\pm$1.00} & 0.5611 \\
 & Diffusion-20 & 8.47M & 0.4161$^\ddagger$ & \textbf{98.17} & \textbf{36.42} & 28.121 & 26.277 & 57.37{\scriptsize$\pm$1.63} & \textbf{0.5453} \\
 & ResMoB-64 (Parameter) & 1.63M & 27.6037 & 102.40 & 38.13 & 27.685 & 25.526 & 55.40{\scriptsize$\pm$1.25} & 0.5917 \\
 & ResMoB-64 (Posterior) & 1.63M & 27.6037 & 103.68 & 38.18 & 27.356 & 25.665 & \textbf{58.32}{\scriptsize$\pm$1.53} & 0.5897 \\
 & Walsh $M{=}4$ & 1.63M & 27.5380 & 100.79 & 38.47 & \textbf{27.272} & 25.027 & 55.97{\scriptsize$\pm$0.99} & 0.5479 \\
 & Walsh $M{=}8$ & 2.72M & \textbf{27.5190} & 100.02 & 38.20 & 27.330 & \textbf{24.999} & 56.16{\scriptsize$\pm$1.38} & 0.5488 \\
\midrule
\multirow{4}{*}{QLIP-28} & IndBCE & 14K & 23.8048 & 179.72 & 136.54 & 48.645 & 41.361 & 31.15{\scriptsize$\pm$1.49} & 0.6372 \\
 & ResMoB-64 (Parameter) & 1.49M & \textbf{22.4500} & \textbf{120.09} & 61.04 & \textbf{26.940} & 24.435 & \textbf{50.13}{\scriptsize$\pm$2.15} & 0.5713 \\
 & ResMoB-64 (Posterior) & 1.49M & \textbf{22.4500} & 120.33 & \textbf{59.86} & 27.314 & \textbf{24.299} & 48.53{\scriptsize$\pm$1.34} & 0.5691 \\
 & Walsh $M{=}4$ & 1.38M & 22.6888 & 127.00 & 67.75 & 28.578 & 25.229 & 48.61{\scriptsize$\pm$1.67} & \textbf{0.5535} \\
\bottomrule
\end{tabular*}
\vskip 0.04in
\begin{minipage}{\textwidth}
\footnotesize The loss column gives exact token NLL in bits except for $^\dagger$ random-order masked BCE and $^\ddagger$ diffusion $x_1$-MSE. BAR and diffusion are local implementations on the shared architecture. Both ResMoB-64 rows use the same checkpoint.
\end{minipage}
\end{table}

\begin{table}[htbp]
\centering
\caption{\textbf{Settings transferred from 32 to 16 outer steps.} Each 16-step run uses the 32-step choice of $w$ and temperature $T$. Diffusion uses noise scale in place of $T$. Dashes denote settings without a reported transfer run.}
\label{tab:joint_transfer}
\vskip 0.06in
\small
\setlength{\tabcolsep}{4pt}
\begin{tabular*}{0.95\textwidth}{@{\extracolsep{\fill}}lrrrr@{}}
\toprule
& \multicolumn{2}{c}{BitDance-32} & \multicolumn{2}{c}{QLIP-28} \\
\cmidrule(lr){2-3}\cmidrule(lr){4-5}
Head & $(w,T)$ & 16-step FID & $(w,T)$ & 16-step FID \\
\midrule
IndBCE & $(7,0.70)$ & 31.264 & $(7,0.70)$ & 53.893 \\
BAR-4 (60 epochs) & $(7,0.85)$ & 37.165 & --- & --- \\
BAR-8 (60 epochs) & $(7,0.85)$ & 36.162 & --- & --- \\
BAR-4 (100 epochs) & $(7,0.85)$ & 32.053 & --- & --- \\
BAR-8 (100 epochs) & $(6,0.85)$ & 31.737 & --- & --- \\
Diffusion-20 & $(6,0.85)$ & 28.034 & --- & --- \\
ResMoB-64 (Parameter CFG) & $(5,0.85)$ & 28.217 & $(7,0.70)$ & 27.584 \\
ResMoB-64 (Posterior CFG) & $(6,0.85)$ & 27.602 & $(7,0.70)$ & 27.838 \\
Walsh $M{=}4$ & $(5,0.85)$ & 28.713 & $(7,0.70)$ & 29.343 \\
Walsh $M{=}8$ & $(5,0.85)$ & 28.157 & --- & --- \\
\bottomrule
\end{tabular*}
\end{table}

\clearpage
\subsection{Frozen generator timing and empirical frontiers}
\label{app:timing_details}
\begingroup
\setlength{\intextsep}{7pt}

\begin{table}[htbp]
\centering
\caption{\textbf{Latency on an RTX~4090.} End-to-end time is measured directly. The isolated head column extrapolates the median single-step batch time to ms/image by multiplying by $256/B$ at $B=64$. Speedup pairs use batches of 1 and 64.}
\label{tab:latency_full}
\vskip 0.06in
\footnotesize
\setlength{\tabcolsep}{1.6pt}
\begin{tabular*}{\textwidth}{@{\extracolsep{\fill}}llrrrrrrr@{}}
\toprule
& Head & \shortstack{CFG\\$w/T$} & \shortstack{Head est.\\batch 64} & \shortstack{End-to-end\\batch 1} & \shortstack{End-to-end\\batch 64} & \shortstack{vs.\ 20 steps\\1 / 64} & \shortstack{vs.\ 100 steps\\1 / 64} & \shortstack{50k\\FID} \\
\midrule
\multirow{10}{*}{B} & Diffusion-100 & L3.2/1.00 & 257.07 & 16,150.7 & 317.22 & 0.26/0.37 & 1.00/1.00 & 1.707 \\
 & Diffusion-20 & L3.2/1.00 & 55.05 & 4,216.3 & 117.42 & 1.00/1.00 & 3.83/2.70 & 1.683 \\
 & Diffusion-10 & L3.2/1.00 & 29.52 & 2,691.4 & 92.64 & 1.57/1.27 & 6.00/3.42 & --- \\
 & Diffusion-5 & L3.2/1.00 & 16.46 & 1,930.1 & 80.60 & 2.18/1.46 & 8.37/3.94 & --- \\
 & IndBCE & L5.6/0.90 & 0.58 / 0.18 & 882.0 & 59.51 & 4.78/1.97 & 18.31/5.33 & 3.823 \\
 & ResMoB (Parameter) & L5.6/0.90 & 2.24 / 0.56 & 1,041.3 & 60.05 & 4.05/1.96 & 15.51/5.28 & 2.939 \\
 & ResMoB (Posterior, eager) & L5.6/0.90 & 37.91 & 3,426.5 & 83.66 & 1.23/1.40 & 4.71/3.79 & 3.072 \\
 & ResMoB (Posterior, compiled) & L5.6/0.90 & 1.76$^\star$ & 975.5 & 65.54 & 4.32/1.79 & 16.56/4.84 & 3.072 \\
 & Walsh $M{=}4$ & L4.0/0.90 & 1.68 / 0.48 & 1,000.1 & 59.75 & 4.22/1.97 & 16.15/5.31 & 2.727 \\
 & Walsh $M{=}8$ & L4.0/0.90 & 1.97 / 0.55 & 996.5 & 60.05 & 4.23/1.96 & 16.21/5.28 & 2.690 \\
\midrule
\multirow{11}{*}{H} & Diffusion-100 & L4.55/1.00 & 403.87 & 27,505.4 & 562.13 & 0.28/0.42 & 1.00/1.00 & 1.256 \\
 & Diffusion-20 & L4.55/1.00 & 84.92 & 7,620.4 & 234.45 & 1.00/1.00 & 3.61/2.40 & 1.220 \\
 & Diffusion-10 & L4.55/1.00 & 45.18 & 4,918.0 & 188.73 & 1.55/1.24 & 5.59/2.98 & --- \\
 & Diffusion-5 & L4.55/1.00 & 25.17 & 3,702.5 & 172.26 & 2.06/1.36 & 7.43/3.26 & --- \\
 & IndBCE & C3.0/0.95 & 0.57 / 0.27 & 1,693.7 & 139.88 & 4.50/1.68 & 16.24/4.02 & 3.408 \\
 & ResMoB (Parameter) & C3.0/0.95 & 2.22 / 0.82 & 1,811.6 & 139.41 & 4.21/1.68 & 15.18/4.03 & 2.753 \\
 & ResMoB (Posterior, eager) & C2.5/0.95 & 45.44 & 4,828.4 & 164.97 & 1.58/1.42 & 5.70/3.41 & 2.535 \\
 & ResMoB (Posterior, compiled) & C2.5/0.95 & 2.12$^\star$ & 2,398.4 & 147.59 & 3.18/1.59 & 11.47/3.81 & 2.535 \\
 & Walsh $M{=}4$ & C2.5/0.95 & 1.82 / 0.72 & 1,878.1 & 139.34 & 4.06/1.68 & 14.65/4.03 & 2.633 \\
 & Walsh $M{=}4$ & L6.5/0.90 & --- & 1,893.9 & 140.12 & 4.02/1.67 & 14.52/4.01 & 2.357 \\
 & Walsh $M{=}8$ & L6.5/0.90 & 2.17 / 0.80 & 1,889.1 & 139.46 & 4.03/1.68 & 14.56/4.03 & 2.308 \\
\bottomrule
\end{tabular*}
\vskip 0.04in
\begin{minipage}{\textwidth}
\footnotesize Head pairs denote eager / CUDA Graph timings. A star marks compiled posterior inference. Isolated heads use 8 warmups and 30 timed steps (4 and 20 for diffusion). End-to-end runs use 5 warmups and 20 timed batches, except for 100-step diffusion (3 warmups, 10 batches at $B=1$ and 20 at $B=64$). Dashes indicate unmeasured entries.
\end{minipage}
\end{table}

\begin{figure}[!htbp]
\centering
\includegraphics[width=0.85\textwidth]{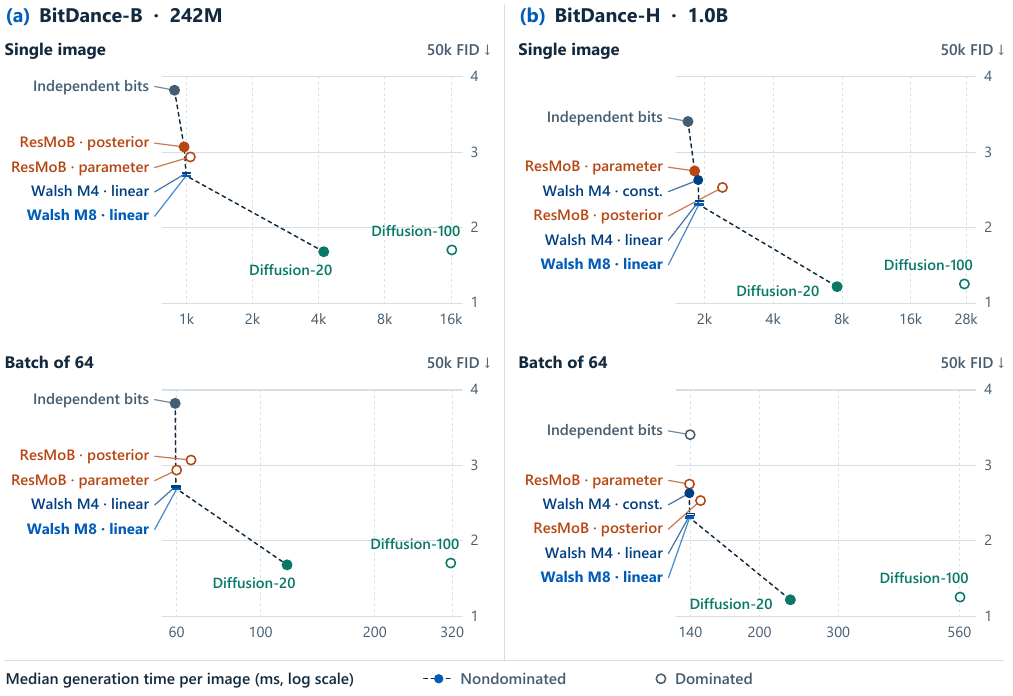}
\caption{\textbf{Empirical quality--latency frontiers.} Dashed lines connect nondominated points using unrounded median times and 50k FIDs. Short marks indicate linear Walsh heads. Posterior mixture timings use compiled inference.}
\label{fig:frontier_curves}
\end{figure}
\endgroup

\end{document}